\documentclass{sparkwm}             

\newcommand{\rola}{RoLA}
\usetikzlibrary{decorations.pathreplacing}

\definecolor{figstu}{HTML}{E8590C}      \definecolor{figstuF}{HTML}{FFF0E5}
\definecolor{figfrz}{HTML}{3B6EA8}      \definecolor{figfrzF}{HTML}{E9F0F8}
\definecolor{figfake}{HTML}{2F8F5B}     \definecolor{figfakeF}{HTML}{E6F4EC}
\definecolor{figaud}{HTML}{7A4FB0}      \definecolor{figaudF}{HTML}{F1EBF8}
\definecolor{figgr}{HTML}{6B625C}       \definecolor{figgrF}{HTML}{F5F2EF}
\definecolor{figsys}{HTML}{1F7A80}      \definecolor{figsysF}{HTML}{E5F3F3}
\definecolor{figln}{HTML}{CFC5BC}

\providecommand{\sfmedium}{\fontfamily{\sfdefault}\fontseries{medium}\selectfont}
\newcommand{\figtrain}{\textcolor{figstu}{\faFire}}
\newcommand{\figfrozen}{\textcolor{figfrz}{\faSnowflake}}
\newcommand{\fignum}[1]{\tikz[baseline=-0.6ex]\node[circle,fill=sparkink,text=white,inner sep=0.6pt,
  minimum size=3.4mm,font=\sfbold\fontsize{6.5}{7}\selectfont]{#1};}

\tikzset{
  fig/.style={font=\sfmedium\fontsize{7.5}{9}\selectfont, line join=round, line width=0.6pt, >={Latex[length=1.9mm,width=1.65mm]}},
  card/.style={draw=#1, fill=#1F, rounded corners=2.5pt, line width=0.85pt, align=center, inner sep=2pt},
  card/.default=figgr,
  group/.style={draw=figln, fill=figgrF!55, rounded corners=5pt, line width=0.85pt, dashed},
  pill/.style={fill=#1, text=white, rounded corners=4.5pt, inner xsep=5pt, inner ysep=1.8pt,
    font=\sfsemibold\fontsize{7.5}{9}\selectfont},
  pill/.default=sparkink,
  flow/.style={->, line width=1.05pt, draw=figgr},
  lbl/.style={font=\sfmedium\fontsize{6.8}{8}\selectfont, text=figgr, align=center},
  ttl/.style={font=\sfbold\fontsize{7.8}{9.4}\selectfont, align=center},
  cell/.style={draw=white, line width=0.5pt, minimum size=#1, inner sep=0pt},
  cell/.default=2.2mm,
}

\definecolor{figpanel}{HTML}{FBF7F3}  \definecolor{figpanelL}{HTML}{E4D8CD}
\definecolor{figkv}{HTML}{3F8F84}     \definecolor{figgrad}{HTML}{C4503A}
\definecolor{figscore}{HTML}{F6EEDF}  \definecolor{figscoreL}{HTML}{CDB58C}
\definecolor{figgen}{HTML}{EE8A50}
\tikzset{
  panel/.style={draw=figpanelL, fill=figpanel, rounded corners=4pt, line width=1pt},
  mod/.style={draw=figln, fill=white, rounded corners=3pt, line width=0.75pt},
  box/.style={draw=#1, fill=white, rounded corners=2.5pt, line width=0.75pt, align=center, inner sep=2.2pt,
    font=\sfmedium\fontsize{6.6}{7.8}\selectfont},
  box/.default=figgr!55,
  stubox/.style={draw=figgen, fill=figstuF, rounded corners=2.5pt, line width=0.85pt, align=center, inner sep=2.2pt,
    font=\sfmedium\fontsize{6.6}{7.8}\selectfont},
  scorebox/.style={draw=figscoreL, fill=figscore, rounded corners=2.5pt, line width=0.85pt, align=center, inner sep=2.2pt,
    font=\sfmedium\fontsize{6.6}{7.8}\selectfont},
  kv/.style={->, densely dashed, line width=1pt, draw=figkv},
  grad/.style={->, densely dashed, line width=1pt, draw=figgrad},
  order/.style={-{Triangle[length=2.2mm,width=2.6mm]}, line width=2.2pt, draw=figpanelL},
  thumbgt/.style={draw=figgr!75, line width=0.7pt},
  thumbgen/.style={draw=figgen, line width=1.4pt},
  thumbin/.style={draw=figln, line width=0.55pt},
  phead/.style={font=\sfbold\fontsize{8}{9.6}\selectfont, text=sparkink, anchor=north west, inner sep=0pt},
  psub/.style={font=\sfmedium\fontsize{6.6}{8}\selectfont, text=figgr, anchor=north west, inner sep=0pt},
  note/.style={font=\sfmedium\fontsize{6.1}{7.2}\selectfont, text=figgr, align=center, inner sep=0.5pt},
  stg/.style={font=\sfbold\fontsize{7}{8.4}\selectfont, text=sparkink, anchor=north west, inner sep=0pt},
  qchip/.style={draw=figaud, fill=figaudF, text=figaud, rounded corners=1.5pt, inner xsep=1.6pt, inner ysep=0.8pt,
    font=\sfsemibold\fontsize{5.4}{6}\selectfont, densely dashed, line width=0.65pt},
}
\newcommand{\avthumb}[6][thumbgt]{%
  \pgfmathsetmacro{\avvh}{#4*0.5725}\pgfmathsetmacro{\avmh}{#4*0.17}%
  \node[anchor=north west, inner sep=0pt] at ({#2},{#3}) {\includegraphics[width=#4cm,height=\avvh cm]{figures/frames/#5-t#6.jpg}};%
  \node[anchor=north west, inner sep=0pt] at ({#2},{#3-\avvh}) {\includegraphics[width=#4cm,height=\avmh cm]{figures/frames/#5-m#6.png}};%
  \draw[#1] ({#2},{#3}) rectangle ({#2+#4},{#3-\avvh-\avmh});}
\newcommand{\vthumb}[6][thumbin]{%
  \pgfmathsetmacro{\avvh}{#4*0.5725}%
  \node[anchor=north west, inner sep=0pt] at ({#2},{#3}) {\includegraphics[width=#4cm,height=\avvh cm]{figures/frames/#5-t#6.jpg}};%
  \draw[#1] ({#2},{#3}) rectangle ({#2+#4},{#3-\avvh});}
\newcommand{\chthumb}[6][thumbgt]{%
  \pgfmathsetmacro{\avvh}{#4*0.5725}\pgfmathsetmacro{\avmh}{#4*0.17}%
  \node[anchor=north west, inner sep=0pt] at ({#2},{#3}) {\includegraphics[width=#4cm,height=\avvh cm]{figures/frames/#5-c#6.jpg}};%
  \node[anchor=north west, inner sep=0pt] at ({#2},{#3-\avvh}) {\includegraphics[width=#4cm,height=\avmh cm]{figures/frames/#5-cm#6.png}};%
  \draw[#1] ({#2},{#3}) rectangle ({#2+#4},{#3-\avvh-\avmh});}
\newcommand{\evict}[4]{
  \fill[white, opacity=0.72] ({#1},{#2}) rectangle ({#1+#3},{#2-#4});
  \draw[figgr!55, line width=0.85pt] ({#1+0.25*#3},{#2-0.2*#4}) -- ({#1+0.75*#3},{#2-0.8*#4}) ({#1+0.75*#3},{#2-0.2*#4}) -- ({#1+0.25*#3},{#2-0.8*#4});}
\partnerlogos
  {\includegraphics[height=8.5mm]{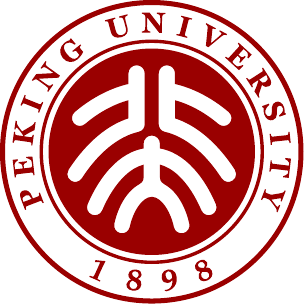}\hspace{2.6mm}%
   \textcolor{sparkline}{\rule[-0.2mm]{0.5pt}{8mm}}\hspace{2.6mm}%
   \includegraphics[height=8.5mm]{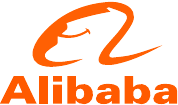}}
  {\includegraphics[height=10mm]{pku-seal-white.pdf}\hspace{3.2mm}%
   \textcolor{white!45}{\rule[-0.2mm]{0.5pt}{9.6mm}}\hspace{3.2mm}%
   \raisebox{2.6mm}{\includegraphics[height=5.2mm]{alibaba-white.pdf}}}

\title[SparkStreamer]{SparkStreamer: A unified acceleration framework for streaming audio-visual generation}
\subtitle{From a 33B offline generator to streaming inference on a consumer GPU}
\reporttype{Technical Report}
\team{SparkStreamer Team}
\author[1,2,*,\ddagger]{Yuxi Liu}
\author[1,*]{Zhengyang Huang}
\author[1,*]{Haiming Sun}
\author[1,*]{Shikun Ruan}
\author[2,\dagger]{Tengxu Sun}
\author[1]{Tianle Liu}
\author[2]{Baole Ai}
\author[2]{Ang Wang}
\author[2]{Haoyu Li}
\author[2]{Jiamang Wang}
\author[2]{Lin Qu}
\author[1,\ddagger]{Yixiang Cai}
\author[1,\ddagger]{Zekun Zhang}
\author[1,\dagger]{Kun Yuan}
\affiliation[1]{Peking University, Melon Group}
\affiliation[2]{Alibaba Group}
\contribution[*]{Equal contribution}
\contribution[\dagger]{Corresponding authors}
\contribution[\ddagger]{Project leader}
\emails{\contactmail{yuxiliu666@stu.pku.edu.cn} & \contactmail{zhangzekun@std.uestc.edu.cn} \\
\contactmail{lingyan.sk@alibaba-inc.com} & \contactmail{kunyuan@pku.edu.cn}}
\metadata[\faBookOpen]{Blog}{https://sparkdiffusion-ar.github.io/}
\metabreak
\metadata[\faGithub]{GitHub}{https://github.com/AlibabaResearch/SparkDiffusion}

\abstract{%
MiniMax-H3, a 33B diffusion model, generates video with stereo sound at a quality smaller models cannot match, but it
renders whole clips offline, and its weights do not fit on a consumer card. SparkStreamer is a unified
acceleration framework for streaming audio-visual generation: it turns the frozen H3 into a model that generates
video and stereo sound chunk by chunk (\textbf{0.7\,s} of 24\,fps video per 5-latent chunk, \textbf{4} denoising steps), from text, a first
frame and a camera trajectory, for 20\,s video generation. Sparse attention and MXFP8 quantization enter the
pipeline as training stages, each placed where streaming makes it learnable, so the released model is the accelerated model. A 20\,s rollout generates \textbf{22.0$\times$} faster than native H3 on four H200 GPUs (\textbf{33.0\,s} DiT, 14.6\,fps); on four
consumer RTX\,5090 GPUs without NVLink, a 20\,s rollout of the Stage-5 model finishes end to end in \textbf{96.62\,s} (\textbf{23.3$\times$} faster
than 50-step native H3 at 2{,}250\,s) with constant per-chunk latency,
and a single RTX\,5090 runs this full 33B audio-visual model, finishing a 6.6\,s request in \textbf{126.7\,s} within 29.1\,GiB.}

\begin{document}
\maketitle

\begin{figure}[!ht]
\centering
\input{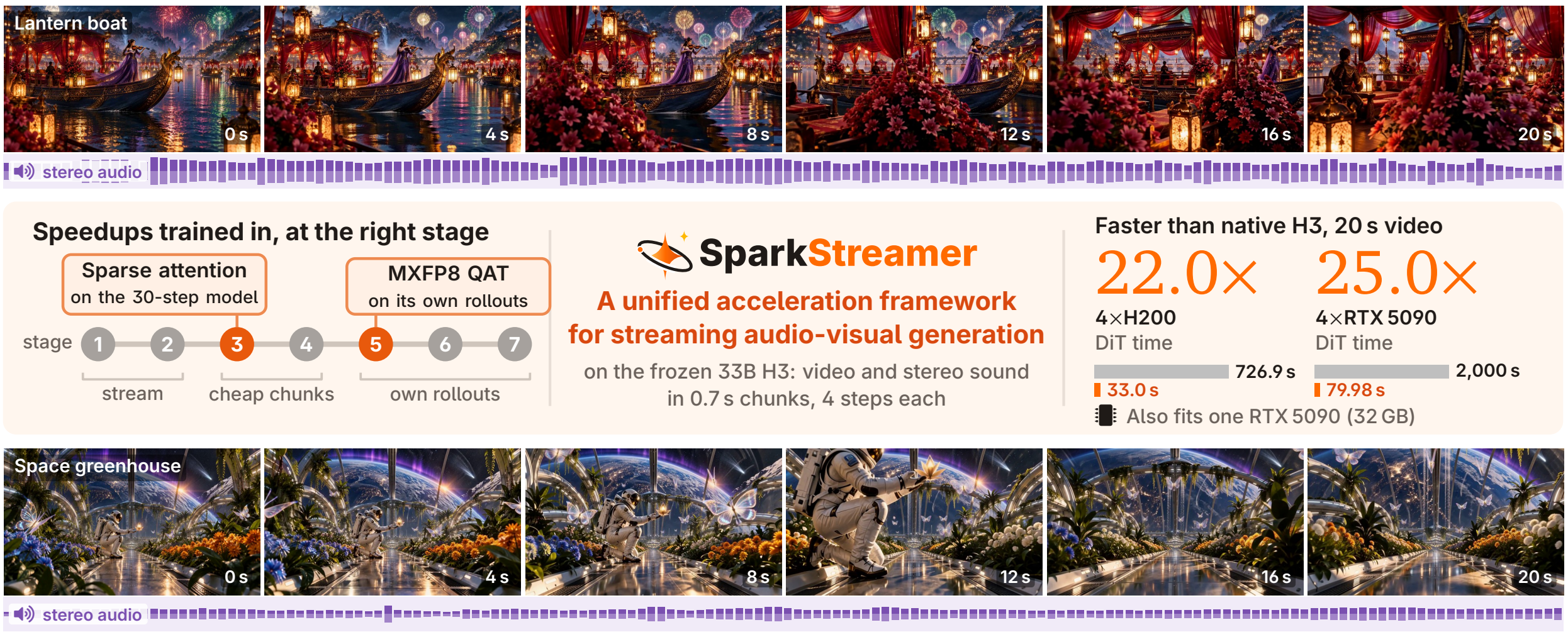}
\caption{\textbf{SparkStreamer, a unified acceleration framework for streaming audio-visual generation.} Two 20\,s rollouts (481 frames) streamed chunk by chunk with stereo sound,
shown at 0, 4, 8, 12, 16 and 20\,s; the strip under each row is the loudness of the whole track, left channel up and right channel down. Each speedup is trained in at the stage
where streaming makes it learnable: sparse attention on the many-step model, before the cut to 4 steps, and MXFP8
quantization-aware training on the model's own rollouts. In DiT time, a 20\,s rollout generates 22.0$\times$ faster
than native H3 on four H200 GPUs and, with the Stage-5 model, 25.0$\times$ faster on four RTX\,5090 GPUs (Sections~\ref{sec:efficiency}
and~\ref{sec:deploy}).}
\label{fig:teaser}
\end{figure}

\section{Introduction}
\label{sec:intro}

Most generated video is wanted as a stream: frames and sound that keep coming, that follow a camera, produced
quickly on hardware a single user owns. The best model for this content today is
H3~\citep{minimax2026h3}, a 33B diffusion transformer that generates video together with
stereo sound at a quality smaller models do not match. But \textbf{it works offline}: it renders a whole clip in one pass,
in 50 steps of refinement, it follows camera instructions only loosely (Section~\ref{sec:data}), and its
weights fill 66\,GB in BF16
(Section~\ref{sec:weight-memory}), twice the 32\,GB of an RTX\,5090 (Section~\ref{sec:5090}). Longer videos cost
proportionally more on datacenter hardware, and each clip must finish rendering before anything can be watched.

\begin{figure}[t]
\centering
\input{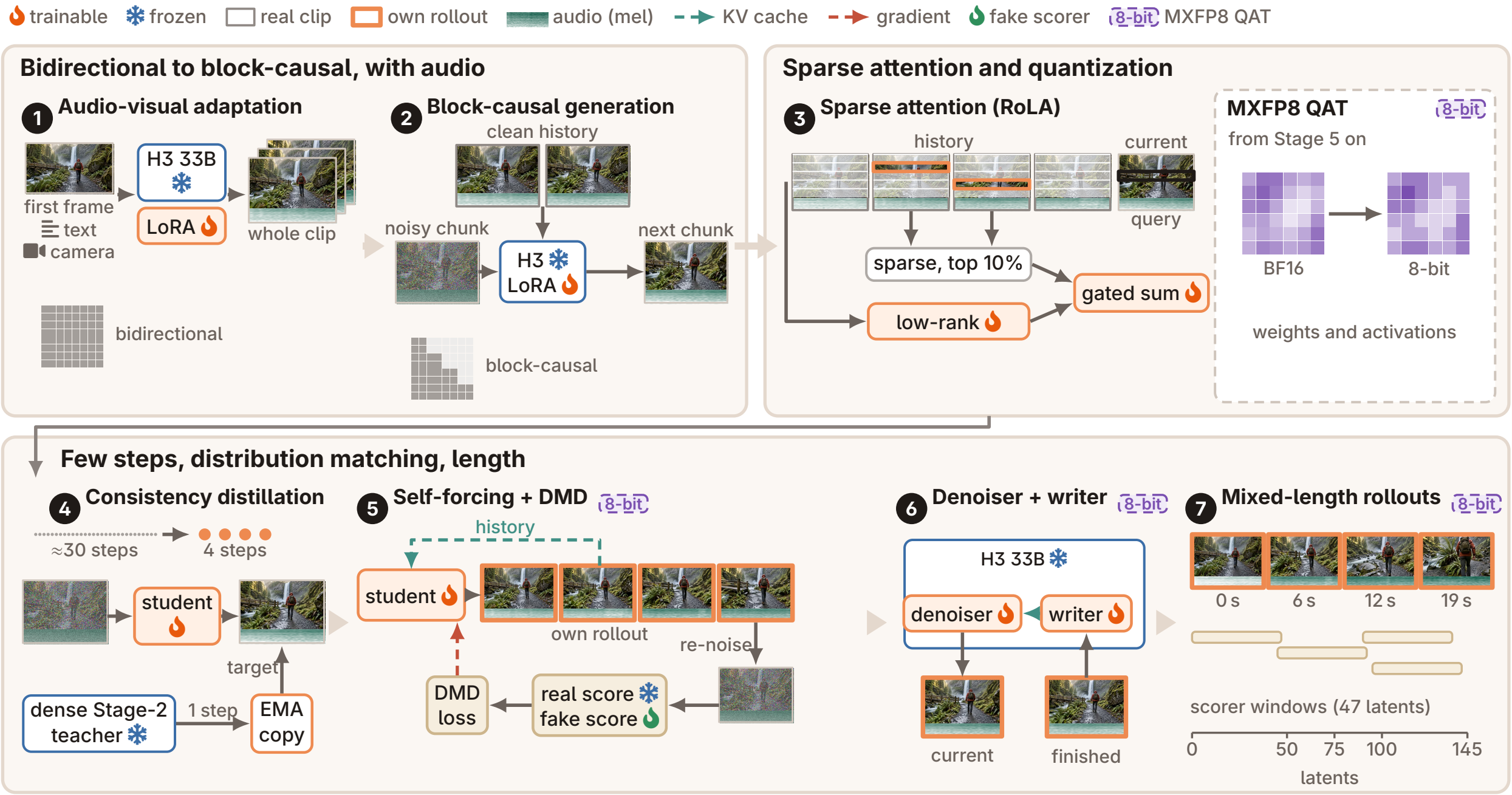}
\caption{The training pipeline. Seven stages run in order, each initializing the next, and fall into three groups---streaming, making each chunk cheap, and rollout training---matching Sections~\ref{sec:phase1}--\ref{sec:extrap}; quantization-aware training in MXFP8 is switched on in Stage~5. Frames and audio (mel) strips in this and the following training figures come from SparkStreamer demos and illustrate the data flow; noisy frames are made by adding noise to a frame.}
\label{fig:pipeline}
\end{figure}

Community releases \textbf{fix one of these problems at a time}. Some shrink or speed up H3 enough to run on a single
RTX\,5090, but the model still renders whole clips offline~\citep{lightx2v2026turbosla,fastvideo2026fasth3qad}.
Some make it stream chunk by chunk, but on the H3 base they either keep the heavy weights and run as a
preview~\citep{lu2026raven} or need eight datacenter GPUs~\citep{nvidia2026streamrender}. The systems that do
stream on one consumer card are built on much smaller models and produce neither H3's picture nor its sound.
Table~\ref{tab:compare} compares these systems with SparkStreamer, and Appendix~\ref{app:related} reviews related
work. No system in Table~\ref{tab:compare} combines all three: streaming, H3's full 33B audio-visual model, and a card a person can buy.

\begin{tcolorbox}[colback=blue!4, colframe=blue!45!black, boxrule=0.6pt, arc=2pt,
  left=8pt, right=8pt, top=6pt, bottom=6pt, fontupper=\small]
\textbf{The question behind this report.} Is there a training recipe that lets H3 stream video and stereo sound on
an RTX\,5090 at a practical speed, with an acceleration framework trained into the recipe and rollouts that reach 20\,s? Prior systems give one half or the other; this report works out the recipe
that gives both.
\end{tcolorbox}

SparkStreamer is that recipe. It generates video and stereo sound \textbf{chunk by chunk}, about \textbf{0.7\,s} at a time,
from a text prompt, a first frame and a camera trajectory, and each chunk costs the same however long the video
grows, so rollouts reach \textbf{20\,s} (Section~\ref{sec:long}). The same engine scales down to consumer cards,
from four RTX\,5090s to a single one (Section~\ref{sec:deploy}).

\begin{figure}[t]
\centering
\input{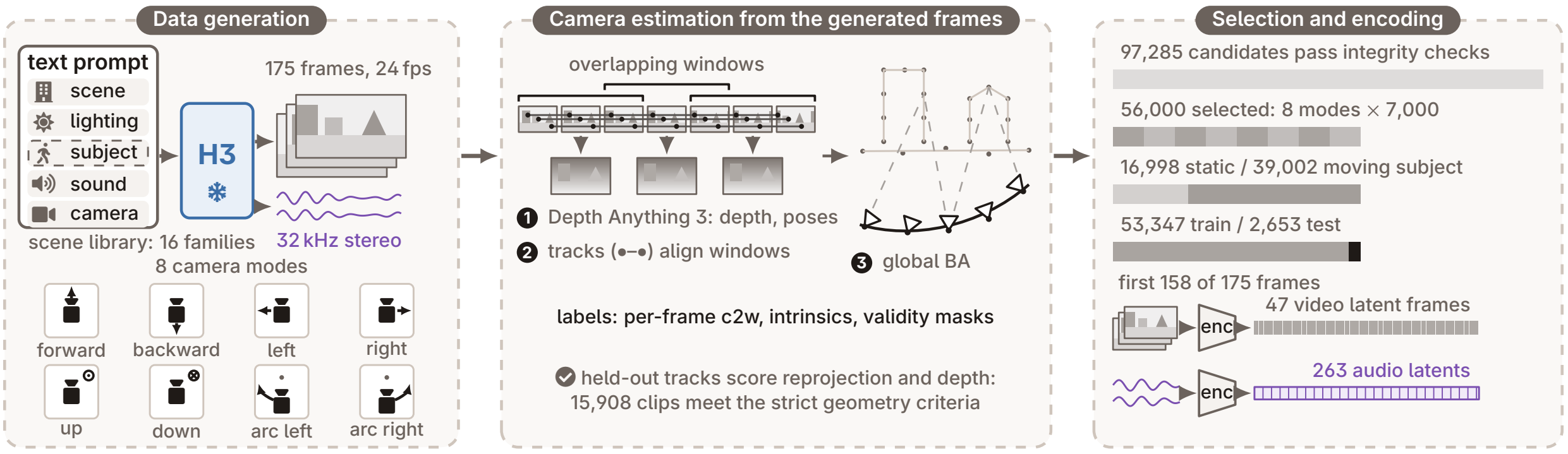}
\caption{Construction of SparkStreamer-Data. Left: H3 generates each clip from a deterministically composed prompt across 16
scene families and eight requested camera modes (drawn top-down, lens along the view; $\odot$ up, $\otimes$ down;
dashed chip: optional subject). Center: Depth Anything 3 on overlapping windows, feature tracks, and global
bundle adjustment (BA) recover per-frame camera-to-world poses (c2w), intrinsics, and validity masks, evaluated with
held-out tracks. Right: integrity-screened clips are selected by per-mode quotas (at most five per scene group), split by scene group, and encoded (enc). Frames, depth maps (near is light), and cameras are
schematic; bars on the right are to scale.}
\label{fig:data}
\end{figure}

\begin{figure}[t]
\centering
\input{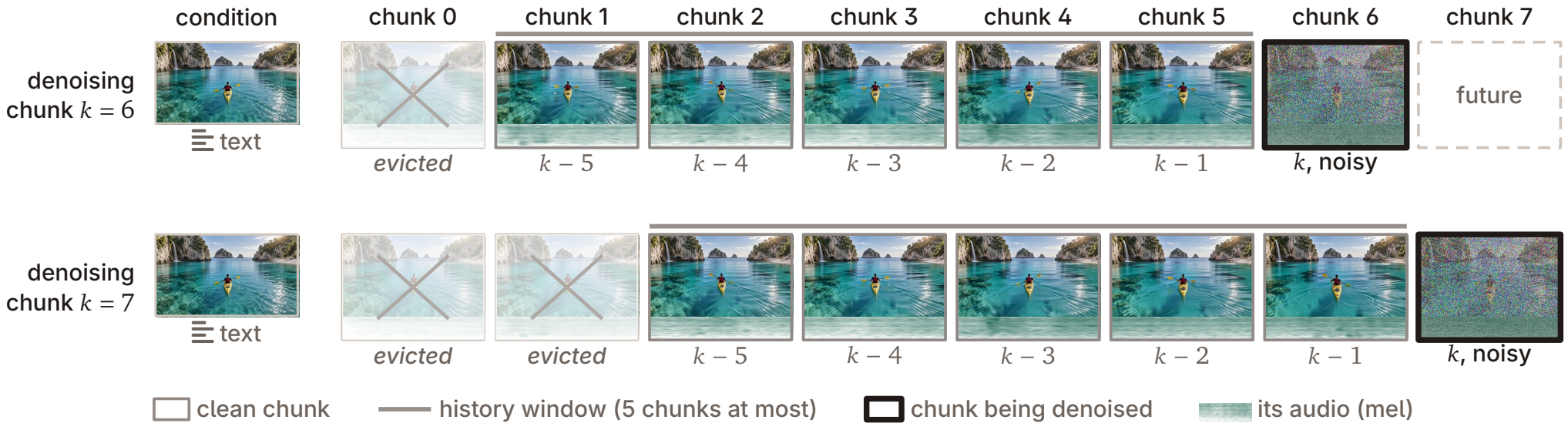}
\caption{Block-causal attention from Stage~2 on. A noisy chunk $k$ (5 video latents, $\approx$0.7\,s) attends to the condition, history chunks $k-5,\dots,k-1$, and itself; older chunks leave the window, so every chunk sees the same layout. From Stage~3 on, video queries attend sparsely (Figure~\ref{fig:rola}), and from Stage~5 on the history chunks are the model's own outputs.}
\label{fig:chunk}
\end{figure}

To build it, we keep the 33B base frozen and train only \textbf{small add-on adapters}, in seven stages that each continue
where the last stopped (Figure~\ref{fig:pipeline}). The first stages teach the model to take a camera trajectory as
input and to draw video and sound together, on 56k clips generated by H3 itself, whose camera paths we recover from
the pixels (Section~\ref{sec:data}, Figure~\ref{fig:data}). Next it learns to generate chunk by chunk: each chunk reads the prompt, the
first frame and at most five earlier chunks, never what comes next (Figure~\ref{fig:chunk}). The 30-step SolarWM~\citep{huang2026solarwm} recipe we build on is then cut to \textbf{4} steps per
chunk~\citep{zhao2026causalforcingpp}.
The last stages close the gap between training and deployment: the model practices on the output it generated
itself, with distribution
matching~\citep{huang2025selfforcing,yin2024dmd2}, and each training video uses a length drawn from a mix that grows
to \textbf{20\,s}, three times the clips the model was taught on (Sections~\ref{sec:phase1}--\ref{sec:extrap}).

These stages make H3 stream. Two further choices make it fit a consumer card, and each must be
made at the right moment of training. \textbf{The first is sparse attention.} RoLA~\citep{zhang2026rola} lets every position read about \textbf{10\%} of the video history in its window,
with a learned selector choosing which parts. Attention grows as the window fills, from 7.4\% of the profile over the
first three chunks to 38.6\% at steady state (Section~\ref{sec:system}), so this is where the savings land. The other
half of the choice is \textbf{when to teach it}: before the cut to 4 steps. A 4-step model starts every step from
heavy noise, where a selector learns from noise; prior work that added sparsity to few-step models hit
exactly this wall~\citep{liu2026sparkdiffusion,wang2026matrixgame3} (Section~\ref{sec:sparse}).

The second choice is \textbf{low-precision arithmetic}. We train attention and the FFN in the MXFP8 format, cutting backbone weights from 66\,GB to
\textbf{47.6\,GB}, and to \textbf{21.6\,GB} on GPU when adaLN weights stay in host memory
(Section~\ref{sec:weight-memory}). Quantization enters when the model first practices on its own output, because
that is the model that ships: it learns to tolerate its own rounding error on its own rollouts
(Section~\ref{sec:rollout}). Together the two choices form the unified acceleration framework for streaming
audio-visual generation: sparse attention inherits the chunk-causal history window, low precision inherits the
rollout the shipped model must survive, and the released weights are the trained ones (native MXFP8 on the RTX\,5090, FP8 on Hopper; Section~\ref{sec:efficiency}).

An inference engine built on vLLM-Omni~\citep{yin2026vllmomni} turns the \textbf{trained sparsity and
quantization into measured speed} on the two GPU families we optimize for, H-series datacenter cards and the RTX\,5090
(Section~\ref{sec:system}). It runs a block-sparse attention kernel that follows the learned
selection and low-precision matrix multiplications, computes the keys and values of the text and first-frame rows
once per request, decodes video on every card while generation continues, and splits the model across four
RTX\,5090s with tensor parallelism.

On four H200 GPUs, the release candidate generates the latents of a 20\,s (481-frame) rollout in \textbf{33.0\,s} (14.6\,fps), \textbf{22.0$\times$} faster than native H3 sampling the same clip bidirectionally in 50 steps
(Section~\ref{sec:efficiency}). On four consumer RTX\,5090 GPUs, the same engine completes a full 481-frame
(20\,s) audio-visual rollout in \textbf{96.62\,s} end to end (\textbf{23.3$\times$} faster than 50-step native H3 at
2{,}250\,s) with flat per-chunk cost, and runs on a single 32\,GB
RTX\,5090 in \textbf{126.7\,s} for a 6.6\,s (158-frame) request (Section~\ref{sec:deploy}). Both RTX\,5090 results time the Stage-5 model (same architecture, MXFP8 format and 10\% routing budget; random \rola{} weights, no writer adapter); the release candidate is not yet timed on these cards.
Figure~\ref{fig:demos} shows five 20\,s demos, and Table~\ref{tab:main} reports quality on
HelixBench~\citep{ke2026helixworld} and on VBench-I2V~\citep{huang2024vbenchpp}.

Our contributions are:
\begin{highlights}
  \item \textbf{SparkStreamer.} An open-source streaming audio-visual generator that turns the offline 33B H3 into a model producing
        video and stereo sound chunk by chunk; mixed-length rollout training carries generation to 20\,s, three times the training clip length; over 32 held-out rollouts, imaging and audio quality drop slightly from the first to the last 6.6\,s window, and no rollout freezes or loops (Section~\ref{sec:long}).
  \item \textbf{A unified acceleration framework for streaming audio-visual generation.} Sparse attention and quantization are stages of the streaming pipeline, each placed where streaming
        makes it learnable: \rola{} sparse attention is taught on the many-step model, before step distillation,
        because routing cannot learn from the heavy noise at which every step of the 4-step schedule starts; MXFP8 quantization-aware
        training enters with the few-step self-rollouts, because that is the model that ships
        (Sections~\ref{sec:sparse} and~\ref{sec:rollout}).
  \item \textbf{Inference engine.} Purpose-built block-sparse attention and MXFP8 kernels, tuned for H-series and RTX\,5090 GPUs, inside an open-source engine built on vLLM-Omni that executes the trained sparse attention and MXFP8 weights (natively on the RTX\,5090, through an FP8 path on the H200), from four H200 GPUs down to one RTX\,5090
        (Sections~\ref{sec:efficiency} and~\ref{sec:deploy}).
\end{highlights}
\begin{table}[t]
\centering
\caption{Streaming generators compared with SparkStreamer: what each trains, where its headline speed is measured, and
what it releases. Status from each paper and its official repositories as of November 28, 2026; SparkStreamer entries
are commitments for this release. $\checkmark$: public; $\triangle$: partial or preview; ---: not identified.
SolarWM: its H3 variant. RAVEN: its H3 preview adapter. Light Forcing and RAVEN generate from text alone;
StreamRender-H3 renders semantic maps from a game engine; all other systems take camera or action input.}
\label{tab:compare}
\scriptsize
\setlength{\tabcolsep}{1.9pt}
\newcommand{\cm}{$\checkmark$}\newcommand{\pt}{$\triangle$}
\begin{tabular}{@{}llclcllcccc@{}}
\toprule
 & & \multicolumn{3}{c}{Training} & \multicolumn{2}{c}{Inference} & \multicolumn{4}{c}{Release} \\
\cmidrule(lr){3-5}\cmidrule(lr){6-7}\cmidrule(l){8-11}
System & Base & Audio & Reduced attention & QAT & Low-bit & GPUs & Weights & Infer. & Train & Data \\
\midrule
SolarWM & H3 (33B) & --- & --- & --- & --- & --- & \cm & \cm & \cm & \cm \\
RAVEN & H3 (33B) & \cm & --- & --- & --- & --- & \pt & \cm & \cm & --- \\
StreamRender-H3 & H3 (33B) & \cm & --- & --- & --- & 8$\times$GB200 & \cm & \cm & --- & --- \\
HelixWorld & LTX-2.3 & stereo & --- & --- & --- & 1$\times$H800 & \pt & \cm & --- & \pt \\
EchoWM & LTX-2.3 & \cm & --- & --- & --- & --- & \pt & \cm & --- & --- \\
SANA-WM & SANA-Video (2.6B) & --- & linear & --- & NVFP4, FP8 & 1$\times$RTX\,5090 & \cm & \cm & \cm & \pt \\
Matrix-Game 3.0 & Wan2.2 (5B) & --- & --- & --- & INT8 & 8+1 GPUs & \pt & \cm & --- & --- \\
WorldPlay2 & Wan2.2 (A14B) & --- & --- & --- & FP8 & 8$\times$H20 & \cm & \cm & --- & --- \\
LingBot-World & Wan2.2 (A14B) & --- & --- & --- & --- & --- & \cm & \cm & --- & --- \\
Yume-1.5 & Wan2.2 (5B) & --- & linear (history) & --- & --- & 1$\times$A100 & \cm & \cm & \pt & \pt \\
ForgeWM & Wan2.1 (1.3B) & --- & --- & --- & --- & 1$\times$H20 & \cm & \cm & \cm & \cm \\
Light Forcing & Wan2.1 (1.3B) & --- & block-sparse, after few-step & --- & FP8 & 1$\times$RTX\,5090 & \cm & \cm & \pt & --- \\
\midrule
\textbf{SparkStreamer} & H3 (33B) & stereo & sparse + low-rank, before few-step & \cm & MXFP8 & 4$\times$RTX\,5090 (also 1$\times$) & \cm & \cm & \cm & --- \\
\bottomrule
\end{tabular}
\end{table}

\section{Data: SparkStreamer-Data}
\label{sec:data}

Real-world video corpora rarely provide synchronized stereo sound, per-frame camera poses, and smooth camera motion together. To supply this supervision on demand, we build \textbf{SparkStreamer-Data}, a dataset of \textbf{56,000 audio-visual clips} generated by H3~\citep{minimax2026h3} (Table~\ref{tab:data}, Figure~\ref{fig:data}). Each clip has 175 frames at $1344\times768$ and 24\,fps, paired with 32\,kHz stereo audio. The construction separates instruction from supervision: the prompts span 16 scene families and request eight camera modes in equal numbers, while the camera labels are recovered from the generated pixels and carry per-clip geometric diagnostics.

H3 generates every clip with its base text-to-audio-video weights (50 sampling
steps) from a prompt composed deterministically from a hand-written scene library and fixed camera templates, so
each scene, soundscape and camera mode can be requested in a chosen proportion. Per-frame camera-to-world poses
and intrinsics are then recovered from the generated frames with Depth Anything 3~\citep{lin2025da3},
feature tracking and global bundle adjustment, and held-out tracks measure every label (median reprojection error
1.01\,px). \textbf{The labels follow the pixels} because H3 follows text camera instructions only partially:
45.8\% of clips match their requested mode, and clean arcs are nearly absent.

Integrity screening, a \textbf{7,000-per-mode quota} and \textbf{scene-disjoint splitting} yield
53,347 training and 2,653 test clips; training encodes the first 158 frames of each into 47 video latents and 263
audio latents. Appendix~\ref{app:data} gives the generation, labeling and selection details
(Tables~\ref{tab:data} and~\ref{tab:adherence}).
\section{Training Pipeline}
\label{sec:method}

Training turns H3 into a generator that produces stereo audio and video chunk by
chunk, keeps each chunk cheap, and reaches complete 20-second videos. The 33B base weights $W_0$ stay
\textbf{frozen}; everything the model learns lives in small adapters on the base. The subsections follow the
\textbf{seven stages} in order, each starting from the model the previous stage finished (Figure~\ref{fig:pipeline},
Table~\ref{tab:stages}).

\subsection{Camera Adaptation and Causal Generation}
\label{sec:phase1}

\begin{figure}[t]
\centering
\input{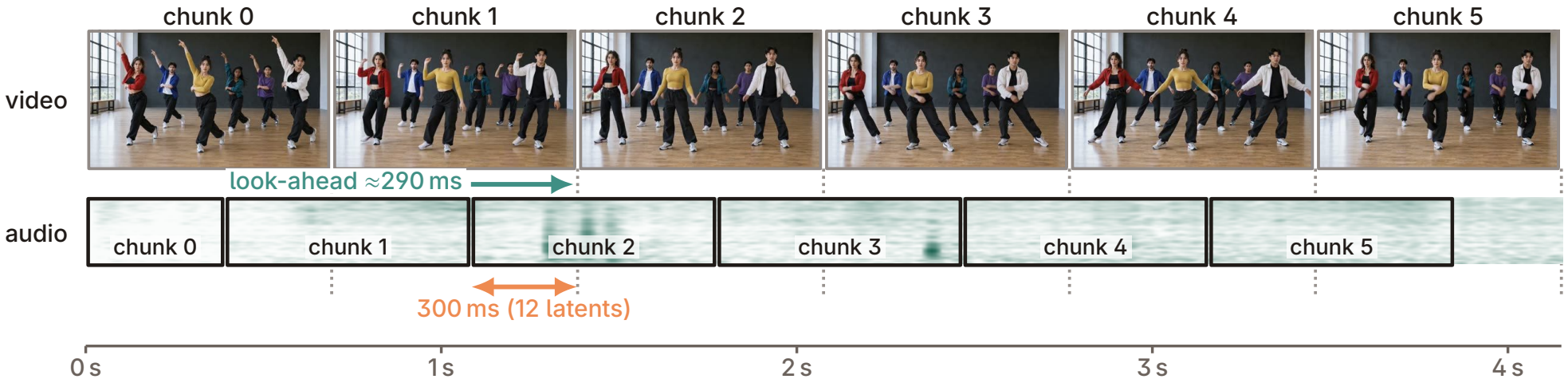}
\caption{Audio chunks end 300\,ms (12 latents of 25\,ms) before their video chunks, drawn to scale. The audio encoder's $\approx$290\,ms look-ahead from the end of audio chunk~1 stops before video chunk~2 begins, so no future sound enters the history; latents keep their timestamps, and the concatenated output stays aligned.}
\label{fig:audio}
\end{figure}

\textbf{From offline to streaming.} H3 denoises a whole clip in one pass, looking in both
directions, and follows camera instructions only loosely, through text (Section~\ref{sec:data}). Streaming asks it to
build each chunk from what came before and to follow a camera trajectory $\pi$ frame by frame.

\textbf{Stage 1: camera adaptation.} Stage 1, on the SparkStreamer-Data clips, teaches the frozen base to follow camera
trajectories, under the base's flow-matching objective (predicting the path from noise to the clean clip). This multi-step
half of the pipeline starts where SolarWM's~\citep{huang2026solarwm} H3 recipe left off: SolarWM cut H3's native
50 denoising steps to 30, so Stages 1--3 train a 30-step model, and only Stage 4 condenses those 30 steps into 4.
The camera enters
through PRoPE~\citep{li2025prope}, a parameter-free change to the positional encoding that stamps each token with
the camera pose of its frame; the LoRA then only has to learn what a trajectory means. Audio trains jointly from
Stage 1 on, because adapting a model on silent clips degrades H3's audio ability.

\textbf{Stage 2: causal chunks.} Stage 2 makes generation causal: clips are cut into chunks of 5 video latents ($\approx$16.6 frames at 24\,fps, or $\approx$0.7\,s of video; 29 chunks for 481 frames). Under a block-causal mask, a noisy chunk $k$ attends only to the text
and first frame $c$, to the five clean chunks before it, and to itself (Figure~\ref{fig:chunk}); it cannot read
future chunks, which is exactly what streaming playback requires. Positions are local to this window, matching
the memory layout (KV cache) used at inference:
\begin{equation}
\mathcal{L}_2 = \sum_k \mathbb{E}_{t,\epsilon}\big\| v_\theta(x_t^{(k)}, t, c, \pi, \mathcal{H}_k) - (\epsilon - x_0^{(k)}) \big\|^2,
\quad \mathcal{H}_k = \{ x_0^{(j)} \}_{j=\max(0,k-5)}^{k-1}.
\label{eq:s2}
\end{equation}
with $x_t^{(k)}$ the noised state of chunk $k$'s clean latents $x_0^{(k)}$ at noise level $t$. Because positions
are window-local, chunk 100 sees the same layout as chunk 6: the cost per chunk stays flat as the video grows.

\label{sec:audio}%
\textbf{Audio: cut 300\,ms early.} Stereo 32\,kHz audio (one latent per 25\,ms) joins the same causal layout from Stage 2 on, with one adjustment:
each audio chunk ends 300\,ms (12 latents) before its video chunk, so H3's $\approx$290\,ms audio-encoder
look-ahead never hears sound from the next chunk (Figure~\ref{fig:audio}). Latents keep their timestamps, so
concatenated playback stays aligned and live playback lags video by about 300\,ms.

\subsection{Sparse Attention on the Multi-Step Model}
\label{sec:sparse}

\begin{figure}[t]
\centering
\input{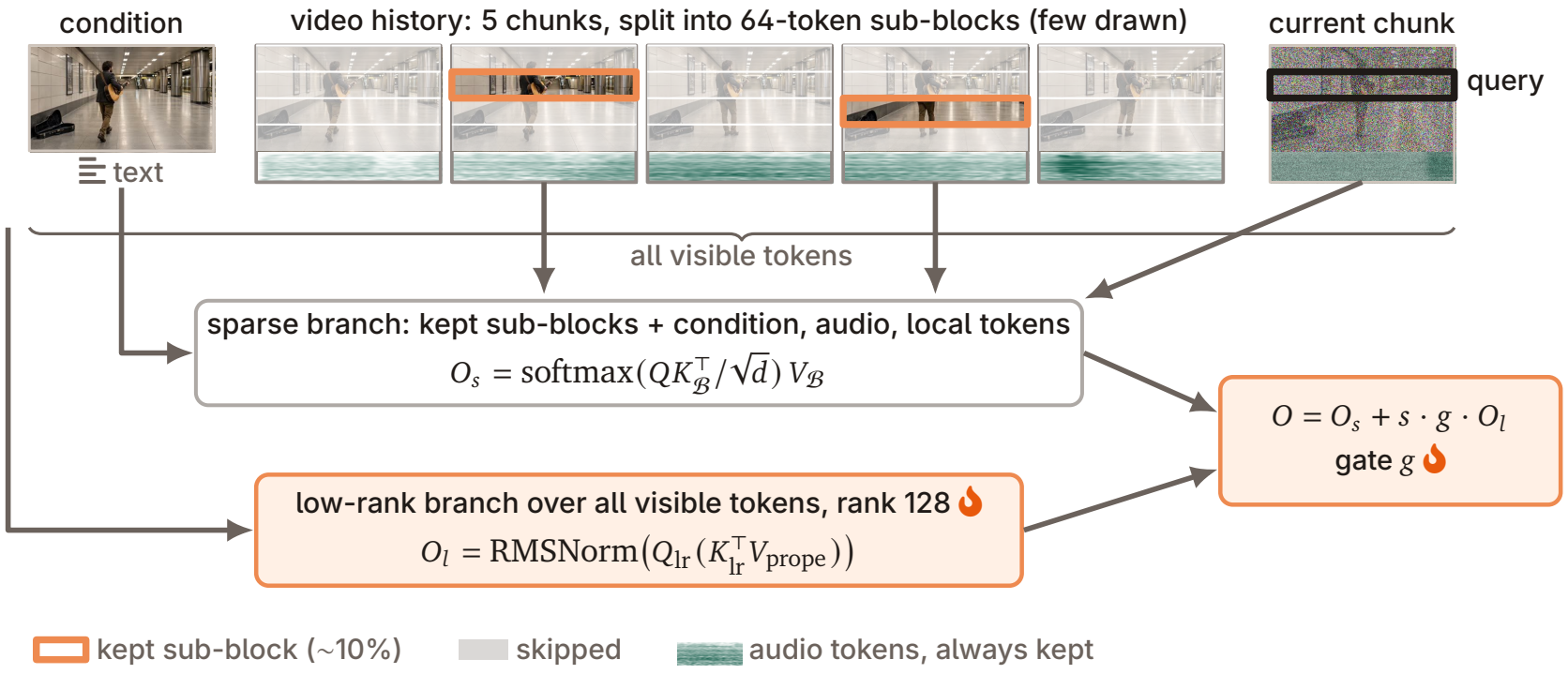}
\caption{\rola{} in Stage~3 (schematic; sub-blocks not to scale). Each query tile attends exactly to the top $\approx$10\% of video-history sub-blocks plus the condition, audio, and local tokens, and a rank-128 low-rank branch summarizes all visible tokens; a learned gate mixes the two outputs. The first two chunks and all audio queries keep dense attention.}
\label{fig:rola}
\end{figure}

\textbf{Stage 3: RoLA routing.} Attention is the cost that grows as the history window fills (Section~\ref{sec:system}). Stage 3 keeps the sliding window between chunks and swaps full attention for
\rola{}~\citep{zhang2026rola} (Figures~\ref{fig:chunk} and~\ref{fig:rola}): inside each chunk, a video query
reads only a small selection of the history. History keys form 64-token blocks; each query block scores the
blocks with mean-pooled features $\bar{q}^{\top}\bar{k}_c$, keeps the top $\approx$10\% of them, and attends to
the selected blocks plus the text and first-frame tokens, the audio, and the local tokens:

\begin{align}
\mathcal{B} = \mathrm{TopK}(\bar{q}^{\top}\bar{k}_{c}), \quad
O_s = \mathrm{softmax}(Q K_{\mathcal{B}}^{\top}/\sqrt{d})\, V_{\mathcal{B}} .
\label{eq:rola_sparse}
\end{align}

A rank-128 branch summarizes all visible tokens in the background and adds the summary back through a learned
per-query gate, so every part of the history still reaches the query in compressed form.

\textbf{Where it applies, and when it is taught.} First, audio queries and the first
two video chunks stay dense---they read the full window~\citep{lv2026lightforcing}: a routing mistake early in
the video would be copied into everything built on it, and the window only fills up from the third chunk on,
where sparsity saves the most. Second, routing is taught while the model still refines each chunk in many steps,
ahead of the cut to 4 steps. Every step of the 4-step video schedule starts at $\sigma\ge0.8$, where the video's
content is still buried in noise, so a selector taught only there would learn from almost pure noise. Prior work
that added sparsity directly to few-step models reports exactly this
failure~\citep{liu2026sparkdiffusion,wang2026matrixgame3} (Appendix~\ref{app:hyper}). Teaching it first also lets
Stage 4 distill the sparse model directly from a dense teacher.

\subsection{Few-Step Consistency Distillation}
\label{sec:steps}

\textbf{Stage 4: four steps per chunk.} The Stage-3 model streams, but each chunk still costs 30 rounds of refinement. Stage 4 cuts that to 4 with discrete causal consistency distillation~\citep{zhao2026causalforcingpp}, where a slow 30-step
teacher teaches a 4-step student to reach the same clean result in four jumps. The noise range is split into 48
bins, and bins 0, 12, 24, and 36 are the four steps inference will take. A frozen Stage-2 checkpoint, with full
attention, is the teacher: it takes one Euler step from bin $n$ to bin $n+1$, and the student's one-jump clean
prediction $f_\theta$ from bin $n$ is trained to match the prediction $f_{\bar\theta}$ of its own exponential
moving average (EMA) copy---a slowly averaged twin of itself---from bin $n+1$:
\begin{align}
x_{n+1} &= x_n + (\sigma_{n+1}-\sigma_n)\, v_{\theta_T}(x_n,\sigma_n), \nonumber\\
\mathcal{L}_4 &= \mathbb{E}_{n}\big\| f_\theta(x_n,\sigma_n) - f_{\bar\theta}(x_{n+1},\sigma_{n+1}) \big\|^2 .
\label{eq:s4}
\end{align}
Student, EMA copy, and teacher all read clean history, so the teacher step costs a single forward pass. Stages
5--7 and inference keep these 4-step schedules for video and audio alike.

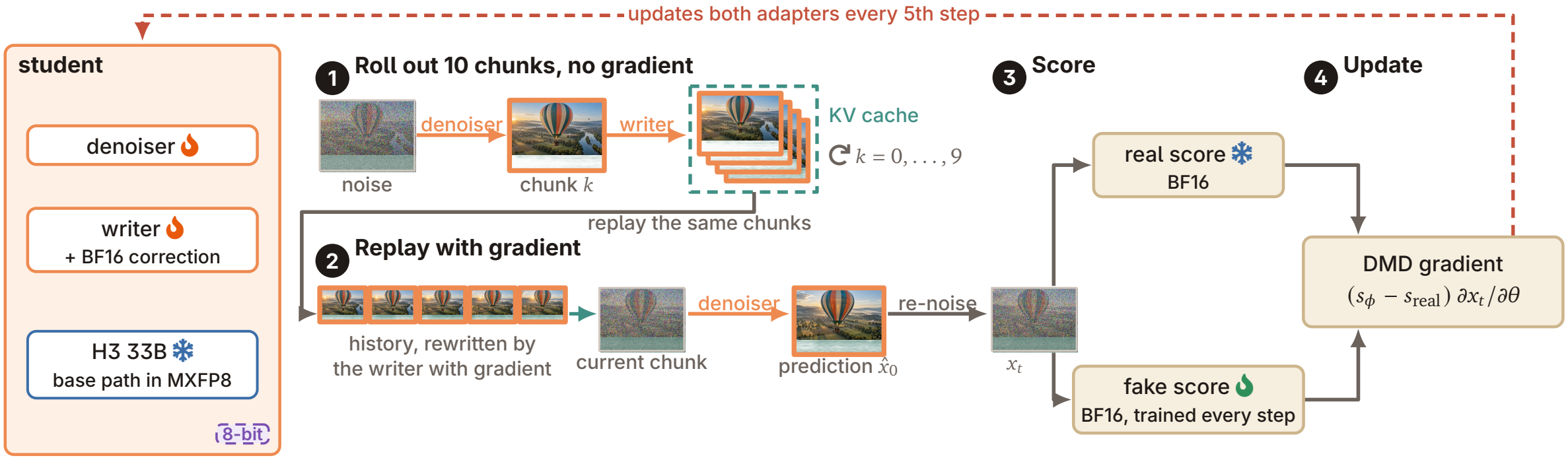
\begin{figure}[t]
\centering
\begin{tikzpicture}[fig, x=1cm, y=1cm]
  \draw[stubox] (0,0.45) rectangle (2.75,4.55);
  \node[stg] at (0.12,4.45) {student};
  \node[stubox, fill=white, minimum width=2.3cm] (den) at (1.375,3.55) {denoiser \figtrain};
  \node[stubox, fill=white, minimum width=2.3cm, align=center] (wri) at (1.375,2.6) {writer \figtrain\\{\fontsize{5.8}{6.8}\selectfont + BF16 correction}};
  \node[box=figfrz, minimum width=2.3cm, align=center] (base) at (1.375,1.35) {H3 33B \figfrozen\\{\fontsize{5.8}{6.8}\selectfont base path in MXFP8}};
  \node[qchip, anchor=south east] at (2.65,0.55) {8-bit};
  \node[stg] at (3.1,4.45) {\fignum{1}\ Roll out 10 chunks, no gradient};
  \chthumb[thumbin]{3.15}{4.0}{0.95}{balloon}{00-n}
  \node[note] at (3.625,3.16) {noise};
  \chthumb[thumbgen]{5.05}{4.0}{0.95}{balloon}{00}
  \node[note] at (5.525,3.16) {chunk $k$};
  \draw[flow, draw=figgen] (4.12,3.65) -- node[above, note, text=figgen] {denoiser} (5.03,3.65);
  \foreach \i/\c in {3/03, 2/02, 1/01, 0/00}{\chthumb[thumbgen]{6.95+\i*0.09}{4.07-\i*0.09}{0.82}{balloon}{\c}}
  \draw[kv, -] (6.86,4.14) rectangle (8.13,3.08);
  \node[note, text=figkv, anchor=west] at (8.22,3.85) {KV cache};
  \draw[flow, draw=figgen] (6.02,3.65) -- node[above, note, text=figgen] {writer} (6.83,3.65);
  \node[note, anchor=west] at (8.22,3.45) {\faRedo\ $k=0,\dots,9$};
  \node[stg] at (3.1,2.62) {\fignum{2}\ Replay with gradient};
  \foreach \i/\c in {0/03, 1/04, 2/05, 3/06, 4/07}{\chthumb[thumbgen]{3.15+\i*0.5}{2.12}{0.46}{balloon}{\c}}
  \node[note, align=center] at (4.38,1.42) {history, rewritten by\\the writer with gradient};
  \chthumb[thumbin]{5.95}{2.12}{0.85}{balloon}{08-n}
  \node[note] at (6.375,1.38) {current chunk};
  \draw[kv] (5.65,1.86) -- (5.93,1.86);
  \chthumb[thumbgen]{7.9}{2.12}{0.9}{balloon}{08}
  \node[note] at (8.35,1.33) {prediction $\hat x_0$};
  \draw[flow, draw=figgen] (6.84,1.86) -- node[above, note, text=figgen] {denoiser} (7.86,1.86);
  \draw[flow] (7.5,3.08) -- (7.5,2.88) -- node[pos=0.12, below, note] {replay the same chunks} (2.97,2.88) -- (2.97,1.86) -- (3.13,1.86);
  \node[stg] at (9.88,4.45) {\fignum{3}\ Score};
  \chthumb[thumbin]{9.88}{2.12}{0.85}{balloon}{08-n}
  \node[note] at (10.12,1.33) {$x_t$};
  \draw[flow] (8.84,1.86) -- node[above, note] {re-noise} (9.84,1.86);
  \node[scorebox, minimum width=1.9cm] (real) at (11.85,3.35) {real score \figfrozen\\{\fontsize{5.8}{6.8}\selectfont BF16}};
  \node[scorebox, minimum width=1.9cm] (fake) at (11.85,1.0) {fake score \textcolor{figfake}{\faFire}\\{\fontsize{5.8}{6.8}\selectfont BF16, trained every step}};
  \draw[flow] (10.5,2.14) |- (real.west);
  \draw[flow] (10.5,1.47) |- (fake.west);
  \node[stg] at (13.0,4.45) {\fignum{4}\ Update};
  \node[scorebox, minimum width=2.6cm, minimum height=0.9cm] (dmd) at (14.3,2.18) {DMD gradient\\[1pt]$(s_\phi-s_{\mathrm{real}})\,\partial x_t/\partial\theta$};
  \draw[flow] (real.east) -| ([xshift=-0.75cm]dmd.north);
  \draw[flow] (fake.east) -| ([xshift=-0.75cm]dmd.south);
  \draw[grad] ([xshift=0.8cm]dmd.north) |- (1.375,4.85) -- (1.375,4.59);
  \node[note, text=figgrad, fill=white, inner sep=1pt] at (8.0,4.85) {updates both adapters every 5th step};
\end{tikzpicture}
\caption{One Stage-6 training step. (1)~Without gradients, the denoiser rolls out 10 chunks on the 4-step schedule and the writer writes each finished chunk into the KV cache. (2)~The same chunks are replayed with gradients: the writer rewrites the history and the denoiser predicts the current chunk. (3)~The re-noised prediction is scored by the BF16 real and fake scorers. (4)~Their difference gives the DMD gradient, which updates both adapters every fifth step; the fake scorer trains every step. The base path runs in MXFP8, and the writer adds a BF16 correction (Eq.~\ref{eq:s6}).}
\label{fig:sgf}
\end{figure}

\subsection{Self-Rollout Training with SGF and DMD}
\label{sec:rollout}

Every stage so far fed the model clean, real clips. At deployment, each chunk is built on chunks the model
predicted itself, and an early mistake can compound down the whole video. From Stage 5 on, training faces this
directly: the model first generates 10 chunks (50 latents) end to end without gradients, then replays the same
rollout with gradients via self-forcing~\citep{huang2025selfforcing} and Self Gradient
Forcing~\citep{zhuang2026sgf}, so each chunk's loss also shapes how earlier chunks were written into the memory
cache. Rollout quality is judged by DMD2~\citep{yin2024dmd2}: a frozen \emph{real} scorer ($s_{\mathrm{real}}$)
and a \emph{fake} scorer ($s_\phi$) trained on the student's own samples act as two quality judges, and the gap
between their judgments, back-propagated through the sample, updates the student. Both scorers start from the
Stage-1 model, so each still judges audio, and run in BF16.

\textbf{Stage 5: quantization trains in.} The 4-step student is the model that ships, so quantization enters with the first
self-rollouts: in every student forward pass, the
LoRA is merged into $W_0$, and the weights and activations of all 300 attention and FFN linear layers in the 50
backbone blocks are rounded to 8-bit MXFP8~\citep{rouhani2023mx}, written $Q(\cdot)$, one scale per 32
values---half the bits of the usual 16-bit arithmetic---with gradients passed through to the adapters. Training thus sees the arithmetic the RTX\,5090 runs natively, and the student learns to tolerate its own rounding error on its own rollouts; Hopper GPUs approximate this arithmetic with per-channel FP8 (Section~\ref{sec:efficiency}; weight memory: Section~\ref{sec:weight-memory}).

\textbf{Stage 6: two roles.} Stage 6 splits the adapters into two roles. Writing chunks into the memory cache and denoising the active chunk
pull shared adapters in conflicting directions~\citep{su2026sgfplus}. SGF+ gives each role its own model, but a
second full 33B copy costs too much, so Stage 6 follows the lighter dual-LoRA variant from the SGF+ code: the
Stage-5 LoRA is copied into a \emph{denoiser} ($B_dA_d$) that predicts the active chunk and a \emph{writer}
($B_wA_w$) that maintains the history, with \rola{} split the same way (Figure~\ref{fig:sgf}). To keep a single
quantized matrix multiplication per linear layer, as at deployment, the writer adds a BF16 correction on
unquantized activations to the quantized denoiser output:
\begin{equation}
y_{\mathrm{write}} = Q(W_0+B_dA_d)\,Q(x) \;+\; (B_wA_w - B_dA_d)\,x .
\label{eq:s6}
\end{equation}
Stage 6 keeps the SGF+ training procedure unchanged, from the rollout and replay passes to the loss and
hyperparameters. Our changes only adapt it to a 33B audio-visual student with sparse attention and MXFP8: \rola{}
split between the roles, the BF16 correction with its custom backward pass, and per-role copies of the text and
first-frame rows (Appendix~\ref{app:hyper}).
\subsection{Mixed-Length Rollouts to 20 Seconds}
\label{sec:extrap}

\begin{figure}[t]
\centering
\input{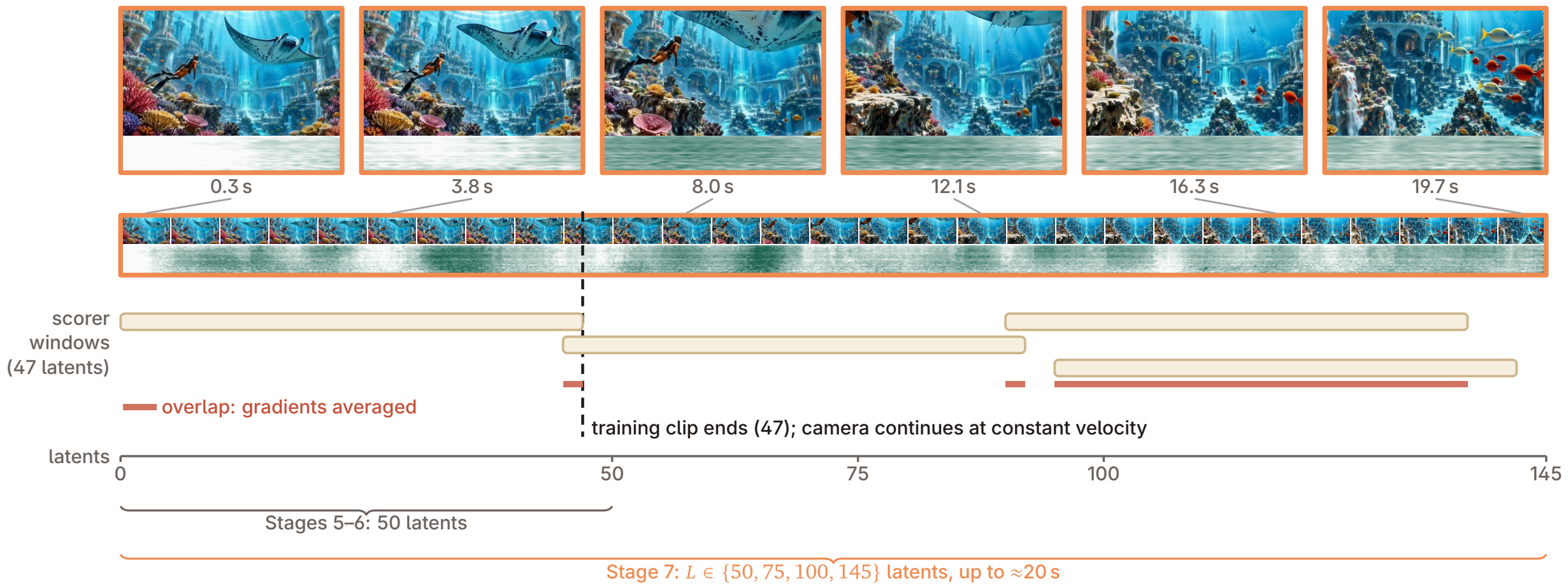}
\caption{Stage~7 on its longest rollout (145 latents, $\approx$20\,s), drawn to scale along the latent axis. Stages~5--6 roll out 50 latents; Stage~7 samples $L\in\{50,75,100,145\}$ and continues the camera at constant velocity past the 47-latent training clip. Both scorers keep their 47-latent input and score overlapping windows (stride 45, the last ending at $L-3$).}
\label{fig:stage7}
\end{figure}

\textbf{Stage 7: mixed-length rollouts.} Stages 5--6 train 10-chunk (50-latent) rollouts, about 7 seconds of video; the model has no practice on anything
longer. Stage 7 stretches it with mixed rollout lengths: each training example draws its length from
$\{50, 75, 100, 145\}$ latents (Figure~\ref{fig:stage7}). Training only at 50 latents would cap how far
inference can reach, while always training at 145 latents would waste compute on the short lengths where most evaluation lives. Past the 47-latent horizon of the training clips,
the camera keeps moving at constant velocity. Both scorers keep their 47-latent input and slide in overlapping
windows across the longer rollout. After 600 steps, Stage 7's live weights are the release candidate: 4-step
sampling, $\approx$10\% block-sparse attention over a 5-chunk window, MXFP8 backbone linears, and separate denoiser and writer adapters. 

\section{Inference System}
\label{sec:system}

\begin{figure}[t]
\centering
\input{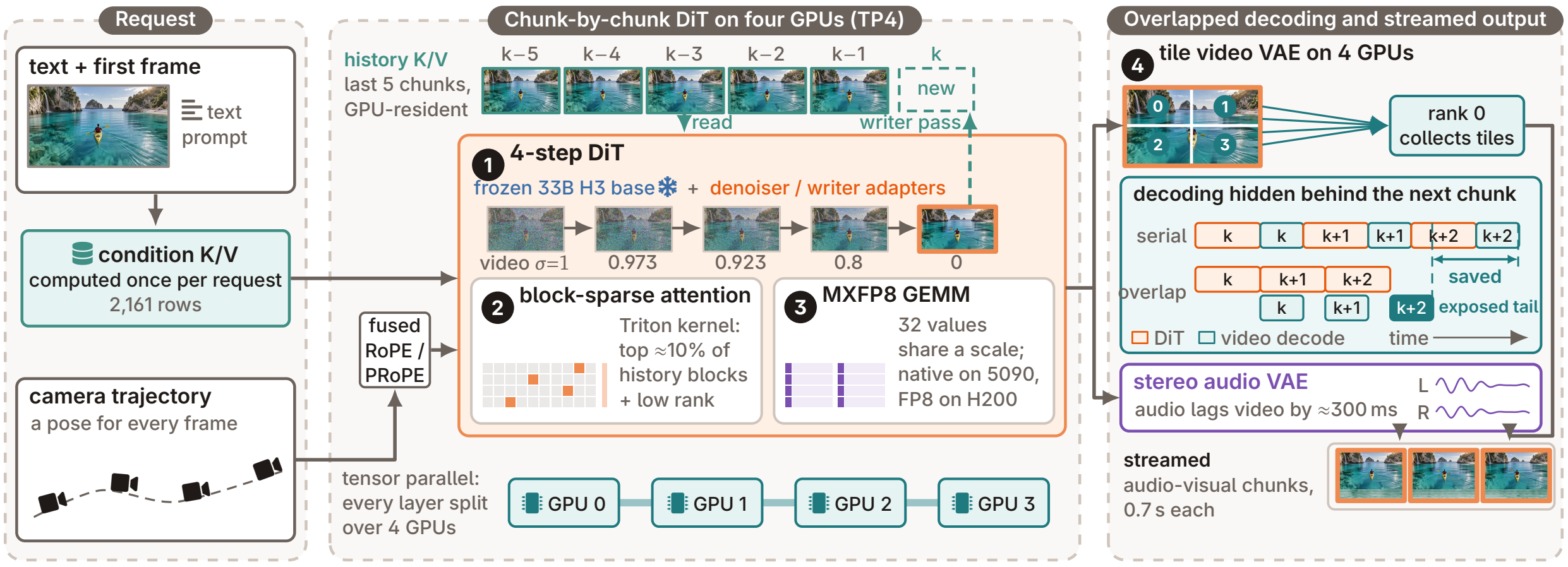}
\caption{The SparkStreamer inference engine serves a request chunk by chunk on four GPUs. Text and first-frame keys
and values are computed once per request. (1)~For each 0.7\,s chunk, the frozen 33B H3 base with the denoiser adapter
runs four denoising steps while reading the K/V of the last five chunks, and the writer adapter then writes the finished
chunk into the window in a separate writer pass; camera poses enter every chunk through fused kernels for RoPE and
PRoPE (the camera-aware positional encoding), and tensor parallelism splits every layer across the four GPUs (a single
RTX\,5090 runs the same loop without it). (2)~The Triton block-sparse attention kernel keeps about 10\% of the history blocks
and adds the low-rank \rola{} branch. (3)~Linear layers run in MXFP8, natively on the RTX\,5090 and through an FP8
path on the H200. (4)~Video decoding is split into tiles, numbered by the GPU that decodes them, and collected on rank~0. Decoded in
series, each chunk would hold back the DiT of the next one; the engine instead decodes chunk~$k$ while the DiT
generates chunk~$k{+}1$, so only the last chunk's decoding adds to the request time: about 1.5\,s on four H200 GPUs (33.0\,s DiT, 34.5\,s end
to end). The 20\,s run on four RTX\,5090 GPUs decodes serially (Section~\ref{sec:deploy}). Stereo audio is decoded per chunk
and plays about 300\,ms behind the video. Frames come from
one demo rollout; the intermediate denoising states, the tile layout and the timeline bars are illustrative. \figfrozen: frozen weights.}
\label{fig:engine}
\end{figure}

\textbf{Purpose-built operators.} The inference engine is the other half of the acceleration framework. Built on
vLLM-Omni~\citep{yin2026vllmomni} and tuned for H-series datacenter cards (H200 in our cluster) and the consumer
RTX\,5090, it centres on two custom kernels that run the trained-in savings natively: a block-sparse attention
kernel that executes exactly the routing \rola{} learned in Stage 3, and an MXFP8 matrix-multiplication path for the
quantized backbone of Stage 5, with fused position-transform kernels around them. The engine targets end-to-end generation time, including decoding; Figure~\ref{fig:engine} shows how it
serves one request.

\textbf{Reduce arithmetic, not kernels.} Dense GEMM and attention kernels already run close to hardware throughput,
so further DiT acceleration has to cut arithmetic volume. The engine pairs the two work-reducing kernels with
request-level scheduling and memory management, so that the savings survive at the full-request level.

\subsection{Block-sparse attention}
Attention cost grows with the KV window, so sparse attention pays mainly at long horizons. Across the first three chunks, attention accounts for only 7.4\% of the profile; once the KV window reaches steady state at roughly 33k rows, attention grows to 38.6\%.

\textbf{The kernel.} To turn learned sparsity into real hardware speedup rather than masked dense computation, we implement a custom Triton block-sparse attention kernel paired with a lightweight low-rank compensation branch. On an RTX\,5090 at TP4 per-rank shapes, the block-sparse kernel reduces full-window attention from 6.63 to 1.50\,ms (Appendix~\ref{app:measure}). Because Triton cannot software-pipeline data-dependent branches, the kernel does not skip invalid key blocks; it redirects them and masks their contribution, which keeps the loop body uniform. We also fuse the surrounding positional and camera-conditioned transformations (RoPE and PRoPE) into custom Triton kernels to reduce intermediate memory traffic and launch overhead.

\textbf{At full-request scale.} Across chunks 5--9 of one rank in the four-card RTX\,5090 profile, long-window attention drops from 8{,}100\,ms with dense FlashAttention over the window to 1{,}817\,ms with block-sparse attention; the routing uses randomly initialized \rola{} weights with top-10\% history selection (17\% effective block density after retaining the mandatory conditioning prefix and current chunk). Full-request latency improves by less, because decoding, collectives and KV staging do not shrink with attention work, which motivates the request-level optimizations below.

\subsection{MXFP8 quantization and weight memory}
\label{sec:weight-memory}
\textbf{Quantized GEMM.} Quantizing weights and activations to MXFP8 lowers both the remaining GEMM cost and the weight footprint. On an RTX\,5090 at TP4 per-rank shapes, native block-scaled MXFP8 projections cut projection time from 4.34 to 2.13\,ms (Appendix~\ref{app:measure}). Block scaling (32 values sharing one exponent) adapts to local dynamic range without calibration data.

\textbf{Weight memory.} Adaptive layer normalization (adaLN) depends only on the denoising timestep, so its weights can stay in host memory while its outputs for the few distinct timesteps of a rollout are computed once and cached. Counted from the parameters, the DiT weights take 66\,GB in BF16, 47.6\,GB with MXFP8 attention and FFN, and 21.6\,GB on the GPU once adaLN also moves to host memory.

\subsection{Request-level scheduling and parallelism}
\textbf{Cached condition rows.} Caching invariant condition rows removes redundant attention work on every denoising step. The 2{,}161 text and first-frame rows (28\% of the packed sequence) never attend to video tokens and carry fixed timesteps. A K/V fingerprint probe across all 50 layers and 51 calls confirmed that no layer modifies them, so we compute and cache their keys and values once per request.

\textbf{Concurrent decoding.} Video decoding runs concurrently with generation on every card. Splitting the variational autoencoder (VAE) decoder spatially into tiles across ranks and transferring each rank's tiles to rank~0 via point-to-point fan-in on a dedicated communicator overlaps decoding with the next chunk's DiT collectives. Neither caching nor concurrent tiling alters the arithmetic; both change when it runs.

Offloading behaves differently at one versus four GPUs: on a single card, slower compute hides weight transfers, whereas on four cards, faster compute exposes them.

\begin{table}[t]
\centering
\caption{Quality and speed of the release candidate. HelixBench: 1,015 cases, each 6.6\,s (158 frames), static
camera, one seed. VBench-I2V: 5,590 image-conditioned videos; five of its ten dimensions are shown here. DiT time: a 20\,s rollout (481 frames) on four H200 GPUs and, with the Stage-5 model, on four RTX\,5090 GPUs.}
\label{tab:main}
\scriptsize
\setlength{\tabcolsep}{1.7pt}
\begin{tabular}{@{}lccccccccccccc@{}}
\toprule
 & \multicolumn{6}{c}{HelixBench} & \multicolumn{5}{c}{VBench-I2V} & \multicolumn{2}{c}{DiT time} \\
\cmidrule(lr){2-7}\cmidrule(lr){8-12}\cmidrule(l){13-14}
Model & KL$\downarrow$ & FAD$\downarrow$ & DeSync$\downarrow$ & ImageBind$\uparrow$ & CLAP$\uparrow$ & Spatial$\uparrow$ &
I2V subj.$\uparrow$ & I2V bg.$\uparrow$ & Smooth.$\uparrow$ & Dynamic$\uparrow$ & Imaging$\uparrow$ & 4$\times$H200 &
4$\times$5090 \\
\midrule
Native H3 (50 steps) & {1.70} & {5.0} & {0.46} & {0.28} & {0.32} & {22} & {0.980} & {0.987} & {0.988} & {0.50} & {0.705} & 726.9\,s & 2{,}000\,s \\
SparkStreamer (4 steps) & 1.94 & 5.43 & 0.59 & 0.21 & 0.26 & 20.4 & 0.988 & 0.995 & 0.990 & 0.260 & 0.732 & \best{33.0\,s} & \best{79.98\,s} \\
\bottomrule
\end{tabular}

\smallskip
{\footnotesize Spatial covers HelixBench's 150 perspective cases: 132 scorable by side, 14 centre-only, and 4 with too
few consecutive frames to score.}
\end{table}

\subsection{Targeting the RTX 5090}
\label{sec:5090}
The same sparse-attention and MXFP8 kernels serve both GPU families, with per-architecture paths underneath. On the
consumer RTX\,5090 (SM120, 32\,GB), the binding constraint shifts from arithmetic throughput to memory capacity and
communication: the card has native block-scaled matrix multiplication and holds the quantized weights, but four
cards connect without NVLink.

\textbf{Two constraints.} Without NVLink, inter-GPU communication takes a large share of chunk time, so
compute--communication overlap matters more than isolated kernel speed; and a per-card VAE copy kept resident for
concurrent decoding competes with model weights and the KV window for the same 32\,GB. The full model still fits on
one card (Section~\ref{sec:deploy}).

\section{Experiments}
\label{sec:results}

\subsection{Setup}
\label{sec:protocol}
\paragraph{Benchmarks}
Audio-visual quality is measured on HelixBench~\citep{ke2026helixworld}, whose 1,015 cases each give a first frame and
an audio-visual caption, the inputs SparkStreamer takes apart from the camera. Its official tool scores six metrics
against frozen reference features: KL divergence (PaSST) and FAD (VGGish) for the audio distribution, DeSync on its 165
event cases, ImageBind and CLAP scores for audio--video and audio--text agreement, and a spatial score for stereo on its
150 perspective cases. Picture quality follows the official VBench-I2V
protocol~\citep{huang2024vbenchpp} on the benchmark's own image-conditioned set (1,118 prompts $\times$ 5 videos
$=$ 5,590 generations): instruction adherence to the condition image (I2V subject and background), subject and
background consistency, motion smoothness, temporal flickering, dynamic degree, aesthetic quality, imaging quality,
and camera-motion instruction following, where dynamic degree exposes videos that stay
consistent by barely moving. Each HelixBench case generates 158 frames (6.6\,s, the training length) with one fixed seed and a
static camera, since HelixBench provides no camera poses.

\paragraph{Long rollouts}
Thirty-two held-out SparkStreamer-Data scenes generate 481 frames (20\,s) each. The camera follows the clip's estimated
trajectory for the first 47 latents and then continues at constant velocity, as in Stage 7. Picture quality follows
VBench-Long~\citep{huang2024vbenchpp}, which splits a long video into short clips, scores each clip and averages the
scores; we report two of its dimensions for custom videos, imaging quality and dynamic degree, over three 6.6\,s
windows, one training length each. Per window we also compute the Audiobox Aesthetics production quality
(PQ)~\citep{tjandra2025audiobox} of the sound, and an automatic check flags frozen frames, loops and silences of at
least 1\,s.

\paragraph{Model and baseline}
Quality results and H200 timings use the release candidate (Stage~7, step 600) with sparse attention and MXFP8;
Section~\ref{sec:efficiency} switches each off. The baseline is native H3, which samples whole clips bidirectionally
in 50 steps from the caption and first frame.

\paragraph{Hardware and timing}
We time two targets at 1344$\times$768 and 24\,fps: four H200 GPUs, and one or four RTX\,5090 GPUs. DiT time runs from
the start of generation to the last latent, per-chunk time divides it by the number of chunks (29 for 481 frames, 10
for 158 frames), throughput in fps divides the generated frame count by DiT time (e.g., 481\,/\,33.0\,s $=$ 14.6\,fps), and end-to-end time adds decoding. On the H200 GPUs each configuration runs two warm-up requests and
we report the third (Appendix~\ref{app:measure}). The RTX\,5090 measurements run the Stage-5 4-step model with randomly
initialized \rola{} weights and load-time MXFP8 packing.

\subsection{Main results}
\label{sec:main}
\textbf{Quality and speed at a glance.} Table~\ref{tab:main} gives the release candidate's audio-visual quality on
HelixBench, its picture quality on VBench-I2V and its DiT time on four H200 GPUs (RTX\,5090 column: Stage-5 model).

\textbf{Strengths and gaps.} SparkStreamer reaches instruction adherence and temporal stability at the level of the
strongest image-to-video models (I2V subject and I2V background above 0.98; subject and background consistency, motion smoothness and temporal
flickering above 0.97). Its motion scores trail behind these: static, pan-right and zoom-out camera instructions are
almost never honored---static, a mode essentially absent from the labeled training data
(Table~\ref{tab:adherence})---and dynamic degree stays below the real-video distribution. On HelixBench, SparkStreamer trails the native H3 row on all six audio-visual metrics.

\subsection{Twenty-second rollouts}
\label{sec:long}
\begin{figure}[t]
\centering
\begin{minipage}[t]{0.33\linewidth}
\centering
\begin{tikzpicture}[baseline=(current axis.south)]
\begin{axis}[
  scale only axis, width=2.9cm, height=3.0cm,
  x tick label style={font=\scriptsize, text=sparkink}, y tick label style={font=\scriptsize, text=sparkgray},
  ylabel style={font=\scriptsize, text=sparkgray}, title style={font=\small\bfseries, text=sparkink},
  axis x line*=bottom, axis y line*=left, axis line style={sparkline}, major tick style={sparkline},
  ymajorgrids, grid style={sparkline, dashed}, clip=false,
  xmin=-0.35, xmax=1.35, ymin=0.5, ymax=0.92, xtick={0,1}, xticklabels={0--6.6\,s,13.4--20\,s}, ytick={0.5,0.6,0.7,0.8},
  ylabel={VBench score}, title={(a) Imaging quality},
]
\addplot[sparkgray!45, line width=0.4pt, mark=none] coordinates {(0,0.766) (1,0.766)};
\addplot[sparkgray!45, line width=0.4pt, mark=none] coordinates {(0,0.75) (1,0.72)};
\addplot[sparkgray!45, line width=0.4pt, mark=none] coordinates {(0,0.736) (1,0.733)};
\addplot[sparkgray!45, line width=0.4pt, mark=none] coordinates {(0,0.715) (1,0.708)};
\addplot[sparkgray!45, line width=0.4pt, mark=none] coordinates {(0,0.751) (1,0.722)};
\addplot[sparkgray!45, line width=0.4pt, mark=none] coordinates {(0,0.786) (1,0.773)};
\addplot[sparkgray!45, line width=0.4pt, mark=none] coordinates {(0,0.754) (1,0.755)};
\addplot[sparkgray!45, line width=0.4pt, mark=none] coordinates {(0,0.779) (1,0.767)};
\addplot[sparkgray!45, line width=0.4pt, mark=none] coordinates {(0,0.758) (1,0.746)};
\addplot[sparkgray!45, line width=0.4pt, mark=none] coordinates {(0,0.759) (1,0.753)};
\addplot[sparkgray!45, line width=0.4pt, mark=none] coordinates {(0,0.762) (1,0.768)};
\addplot[sparkgray!45, line width=0.4pt, mark=none] coordinates {(0,0.777) (1,0.754)};
\addplot[sparkgray!45, line width=0.4pt, mark=none] coordinates {(0,0.763) (1,0.726)};
\addplot[sparkgray!45, line width=0.4pt, mark=none] coordinates {(0,0.738) (1,0.753)};
\addplot[sparkgray!45, line width=0.4pt, mark=none] coordinates {(0,0.727) (1,0.692)};
\addplot[sparkgray!45, line width=0.4pt, mark=none] coordinates {(0,0.725) (1,0.719)};
\addplot[sparkgray!45, line width=0.4pt, mark=none] coordinates {(0,0.769) (1,0.762)};
\addplot[sparkgray!45, line width=0.4pt, mark=none] coordinates {(0,0.721) (1,0.697)};
\addplot[sparkgray!45, line width=0.4pt, mark=none] coordinates {(0,0.746) (1,0.759)};
\addplot[sparkgray!45, line width=0.4pt, mark=none] coordinates {(0,0.719) (1,0.752)};
\addplot[sparkgray!45, line width=0.4pt, mark=none] coordinates {(0,0.782) (1,0.792)};
\addplot[sparkgray!45, line width=0.4pt, mark=none] coordinates {(0,0.738) (1,0.706)};
\addplot[sparkgray!45, line width=0.4pt, mark=none] coordinates {(0,0.745) (1,0.712)};
\addplot[sparkgray!45, line width=0.4pt, mark=none] coordinates {(0,0.725) (1,0.713)};
\addplot[sparkgray!45, line width=0.4pt, mark=none] coordinates {(0,0.757) (1,0.778)};
\addplot[sparkgray!45, line width=0.4pt, mark=none] coordinates {(0,0.746) (1,0.715)};
\addplot[sparkgray!45, line width=0.4pt, mark=none] coordinates {(0,0.785) (1,0.808)};
\addplot[sparkgray!45, line width=0.4pt, mark=none] coordinates {(0,0.782) (1,0.787)};
\addplot[sparkgray!45, line width=0.4pt, mark=none] coordinates {(0,0.741) (1,0.713)};
\addplot[sparkgray!45, line width=0.4pt, mark=none] coordinates {(0,0.755) (1,0.717)};
\addplot[sparkgray!45, line width=0.4pt, mark=none] coordinates {(0,0.764) (1,0.76)};
\addplot[sparkember, line width=0.8pt, dashed, mark=none] coordinates {(0,0.775) (1,0.75)};
\addplot[sparkorange, line width=1.4pt, mark=*, mark size=1.8pt, mark options={fill=white}] coordinates {(0,0.7530) (1,0.7430)};
\node[anchor=east, font=\scriptsize, text=sparkdeep] at (axis cs:-0.06,0.7530) {0.753};
\node[anchor=west, font=\scriptsize, text=sparkdeep] at (axis cs:1.06,0.7430) {0.743};
\node[anchor=north, font=\scriptsize, text=sparkink, align=center, fill=white, inner sep=1pt] at (axis cs:0.5,0.92) {$\Delta=-0.010$\\[-1pt]{\color{sparkgray}$[-0.017,\,-0.003]$}};
\end{axis}
\end{tikzpicture}
\end{minipage}%
\begin{minipage}[t]{0.33\linewidth}
\centering
\begin{tikzpicture}[baseline=(current axis.south)]
\begin{axis}[
  scale only axis, width=2.9cm, height=3.0cm,
  x tick label style={font=\scriptsize, text=sparkink}, y tick label style={font=\scriptsize, text=sparkgray},
  ylabel style={font=\scriptsize, text=sparkgray}, title style={font=\small\bfseries, text=sparkink},
  axis x line*=bottom, axis y line*=left, axis line style={sparkline}, major tick style={sparkline},
  ymajorgrids, grid style={sparkline, dashed}, clip=false,
  xmin=-0.35, xmax=1.35, ymin=4.5, ymax=8.9, xtick={0,1}, xticklabels={0--6.6\,s,13.4--20\,s}, ytick={5,6,7,8},
  ylabel={Audiobox PQ}, title={(b) Audio quality (PQ)},
]
\addplot[sparkgray!45, line width=0.4pt, mark=none] coordinates {(0,6.96) (1,6.76)};
\addplot[sparkgray!45, line width=0.4pt, mark=none] coordinates {(0,7.14) (1,6.65)};
\addplot[sparkgray!45, line width=0.4pt, mark=none] coordinates {(0,6.92) (1,6.95)};
\addplot[sparkgray!45, line width=0.4pt, mark=none] coordinates {(0,7.09) (1,7.11)};
\addplot[sparkgray!45, line width=0.4pt, mark=none] coordinates {(0,6.46) (1,6.02)};
\addplot[sparkgray!45, line width=0.4pt, mark=none] coordinates {(0,6.61) (1,6.12)};
\addplot[sparkgray!45, line width=0.4pt, mark=none] coordinates {(0,6.75) (1,6.72)};
\addplot[sparkgray!45, line width=0.4pt, mark=none] coordinates {(0,6.71) (1,6.5)};
\addplot[sparkgray!45, line width=0.4pt, mark=none] coordinates {(0,6.99) (1,6.82)};
\addplot[sparkgray!45, line width=0.4pt, mark=none] coordinates {(0,6.79) (1,6.65)};
\addplot[sparkgray!45, line width=0.4pt, mark=none] coordinates {(0,6.87) (1,6.14)};
\addplot[sparkgray!45, line width=0.4pt, mark=none] coordinates {(0,7.07) (1,6.84)};
\addplot[sparkgray!45, line width=0.4pt, mark=none] coordinates {(0,6.85) (1,6.56)};
\addplot[sparkgray!45, line width=0.4pt, mark=none] coordinates {(0,6.97) (1,7.12)};
\addplot[sparkgray!45, line width=0.4pt, mark=none] coordinates {(0,6.79) (1,6.55)};
\addplot[sparkgray!45, line width=0.4pt, mark=none] coordinates {(0,6.83) (1,6.25)};
\addplot[sparkgray!45, line width=0.4pt, mark=none] coordinates {(0,6.46) (1,6.5)};
\addplot[sparkgray!45, line width=0.4pt, mark=none] coordinates {(0,6.53) (1,6.38)};
\addplot[sparkgray!45, line width=0.4pt, mark=none] coordinates {(0,6.87) (1,6.39)};
\addplot[sparkgray!45, line width=0.4pt, mark=none] coordinates {(0,6.27) (1,6.35)};
\addplot[sparkgray!45, line width=0.4pt, mark=none] coordinates {(0,7.14) (1,7.36)};
\addplot[sparkgray!45, line width=0.4pt, mark=none] coordinates {(0,7.3) (1,7.17)};
\addplot[sparkgray!45, line width=0.4pt, mark=none] coordinates {(0,6.78) (1,6.78)};
\addplot[sparkgray!45, line width=0.4pt, mark=none] coordinates {(0,6.39) (1,6.28)};
\addplot[sparkgray!45, line width=0.4pt, mark=none] coordinates {(0,6.44) (1,6.3)};
\addplot[sparkgray!45, line width=0.4pt, mark=none] coordinates {(0,7.54) (1,7.69)};
\addplot[sparkgray!45, line width=0.4pt, mark=none] coordinates {(0,6.97) (1,6.5)};
\addplot[sparkgray!45, line width=0.4pt, mark=none] coordinates {(0,6.8) (1,6.74)};
\addplot[sparkgray!45, line width=0.4pt, mark=none] coordinates {(0,6.7) (1,6.52)};
\addplot[sparkgray!45, line width=0.4pt, mark=none] coordinates {(0,6.56) (1,6.08)};
\addplot[sparkgray!45, line width=0.4pt, mark=none] coordinates {(0,6.53) (1,6.8)};
\addplot[sparkember, line width=0.8pt, dashed, mark=none] coordinates {(0,6.52) (1,6.24)};
\addplot[sparkorange, line width=1.4pt, mark=*, mark size=1.8pt, mark options={fill=white}] coordinates {(0,6.8000) (1,6.6200)};
\node[anchor=east, font=\scriptsize, text=sparkdeep] at (axis cs:-0.06,6.8000) {6.80};
\node[anchor=west, font=\scriptsize, text=sparkdeep] at (axis cs:1.06,6.6200) {6.62};
\node[anchor=north, font=\scriptsize, text=sparkink, align=center, fill=white, inner sep=1pt] at (axis cs:0.5,8.9) {$\Delta=-0.18$\\[-1pt]{\color{sparkgray}$[-0.26,\,-0.10]$}};
\end{axis}
\end{tikzpicture}
\end{minipage}%
\begin{minipage}[t]{0.33\linewidth}
\centering
\begin{tikzpicture}[baseline=(current axis.south)]
\begin{axis}[
  scale only axis, width=2.9cm, height=3.0cm,
  x tick label style={font=\scriptsize, text=sparkink}, y tick label style={font=\scriptsize, text=sparkgray},
  ylabel style={font=\scriptsize, text=sparkgray}, title style={font=\small\bfseries, text=sparkink},
  axis x line*=bottom, axis y line*=left, axis line style={sparkline}, major tick style={sparkline},
  ymajorgrids, grid style={sparkline, dashed}, clip=false,
  ybar stacked, bar width=16pt, xmin=-0.6, xmax=1.6, ymin=0, ymax=32, xtick={0,1}, xticklabels={0--6.6\,s,13.4--20\,s},
  ytick={0,8,16,24,32}, ylabel={Rollouts in motion}, title={(c) Dynamic degree},
  after end axis/.append code={\node[font=\scriptsize, text=sparkink] at (axis cs:0,7.5) {15}; \node[font=\scriptsize, text=sparkink] at (axis cs:1,7.5) {15}; \node[font=\scriptsize, text=white] at (axis cs:1,19.0) {+8};},
]
\addplot[fill=sparkgold, draw=none] coordinates {(0,15) (1,15)};
\addplot[fill=sparkorange, draw=none] coordinates {(0,0) (1,8)};
\node[anchor=south, font=\scriptsize, text=sparkink] at (axis cs:0,15) {15/32};
\node[anchor=south, font=\scriptsize, text=sparkink] at (axis cs:1,23) {23/32};
\end{axis}
\end{tikzpicture}
\end{minipage}
\caption{Twenty-second rollouts of the release candidate on 32 held-out SparkStreamer-Data scenes (481 frames
each), scored on the first and the last 6.6\,s window. (a) VBench imaging quality and (b) Audiobox Aesthetics
production quality (PQ) of the sound: each grey line is one rollout, the dashed dark line is the one rollout with
silent stretches, and orange marks the mean. $\Delta$ is the mean paired change with its 95\% bootstrap interval;
rollouts from the same source scene are resampled together. (c) Rollouts that VBench's dynamic-degree test judges
in motion: 15 in both windows, 8 only in the last, none only in the first.}
\label{fig:vlong}
\end{figure}
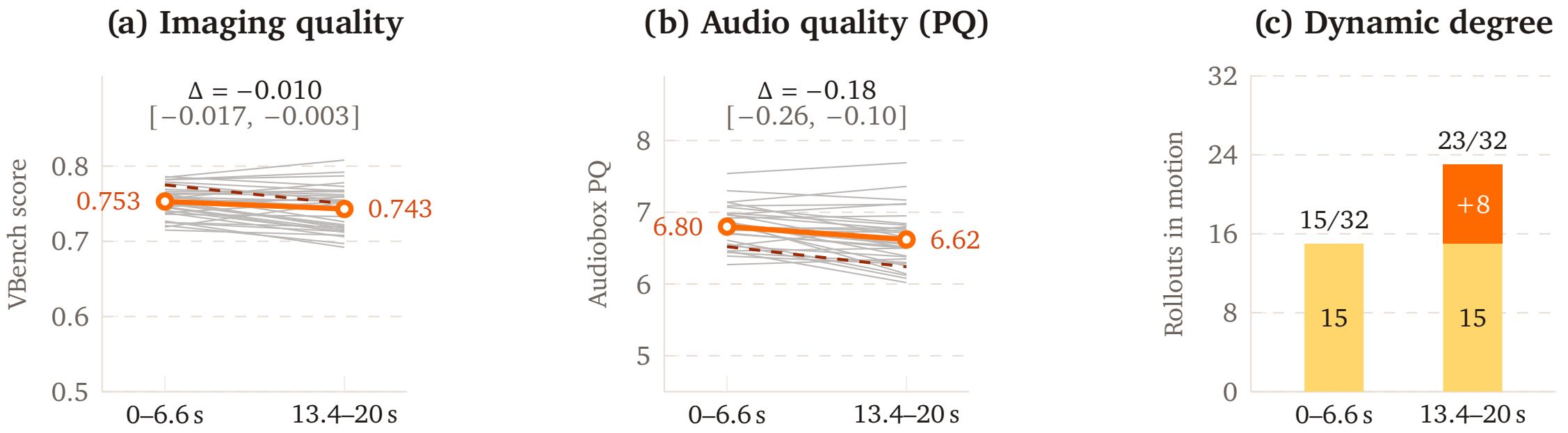

\begin{figure}[t]
\centering
\input{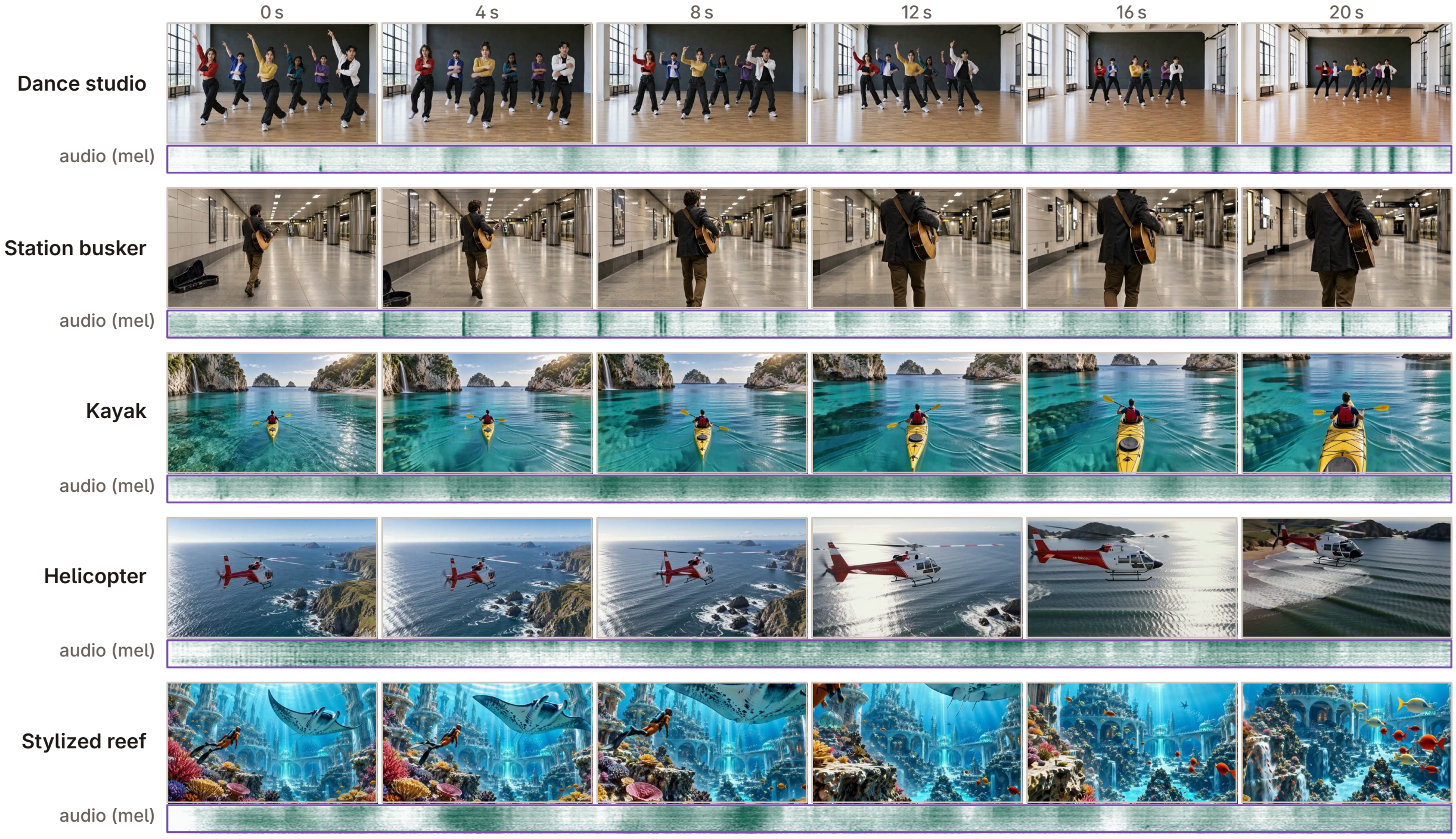}
\caption{Five selected 20\,s (481-frame) SparkStreamer rollouts. Each row shows frames at 0, 4, 8, 12, 16 and 20\,s and,
below them, the mel spectrogram of the whole 20\,s stereo track mixed to mono.}
\label{fig:demos}
\end{figure}

\textbf{Quality over 20\,s.} Figure~\ref{fig:vlong} compares the first and the last 6.6\,s window of the 32
rollouts. Imaging quality falls from 0.753 to 0.743 and audio PQ from 6.80 to 6.62, while motion grows: 15 rollouts
move in the first window and 23 in the last, and none of the early movers comes to rest. The automatic check finds no frozen or looping rollout; one rollout has silent stretches of at least 1\,s, the
first at 3.1\,s. Figure~\ref{fig:demos} shows five selected 20\,s rollouts: a dance studio, a station busker, a kayak, a helicopter over a coast and a stylized reef.

\subsection{Cost and gain of sparsity and quantization}
\label{sec:efficiency}
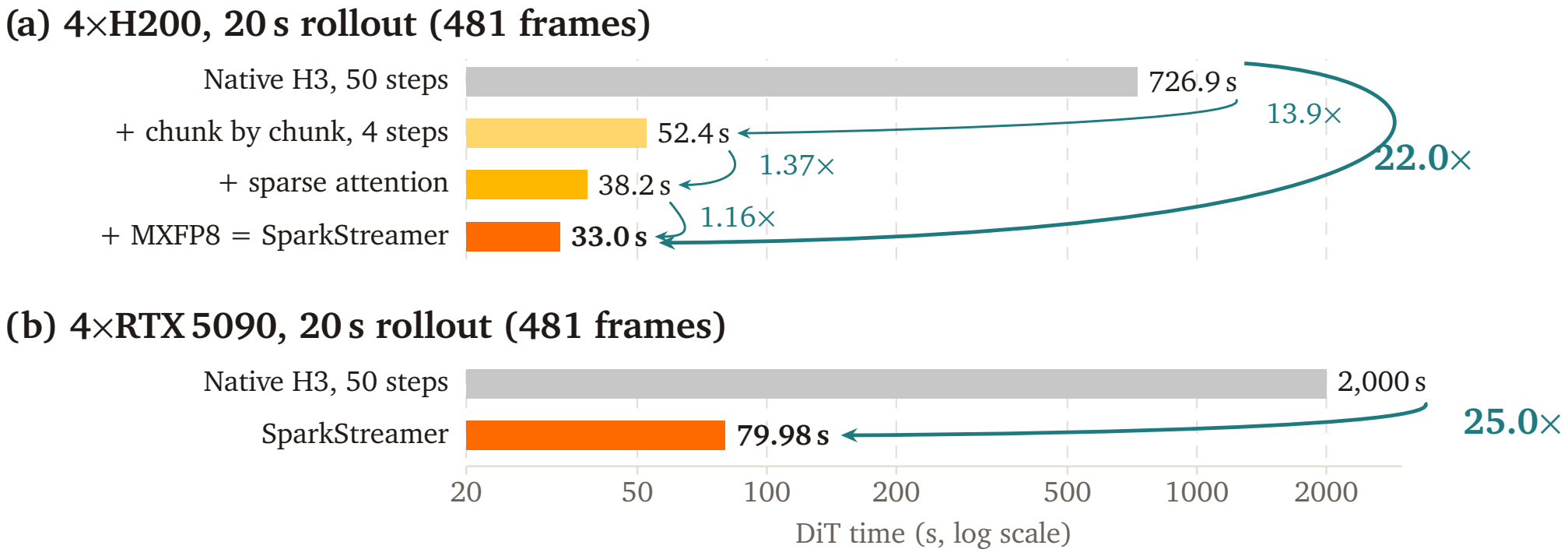
\begin{figure}[t]
\centering
\begin{tikzpicture}[x=1pt, y=1pt, font=\scriptsize,
  stepar/.style={-{Stealth[length=3.2pt, width=2.6pt]}, figsys, line width=0.55pt},
  totalar/.style={-{Stealth[length=4pt, width=3.4pt]}, figsys, line width=0.9pt}]
\node[anchor=base west, font=\small\bfseries, text=sparkink, inner sep=0pt] at (-112, 0.0) {(a) 4$\times$H200, 20\,s rollout (481 frames)};
\node[anchor=east, text=sparkink, inner sep=0pt] at (-4, -11.0) {Native H3, 50 steps};
\fill[black!22] (0, -14.50) rectangle (162.29, -7.50);
\node[anchor=west, text=sparkink, inner sep=1.5pt, font=\scriptsize] (a0) at (163.29, -11.0) {726.9\,s};
\node[anchor=east, text=sparkink, inner sep=0pt] at (-4, -23.5) {+ chunk by chunk, 4 steps};
\fill[sparkgold] (0, -27.00) rectangle (43.50, -20.00);
\node[anchor=west, text=sparkink, inner sep=1.5pt, font=\scriptsize] (a1) at (44.50, -23.5) {52.4\,s};
\node[anchor=east, text=sparkink, inner sep=0pt] at (-4, -36.0) {+ sparse attention};
\fill[sparkamber] (0, -39.50) rectangle (29.23, -32.50);
\node[anchor=west, text=sparkink, inner sep=1.5pt, font=\scriptsize] (a2) at (30.23, -36.0) {38.2\,s};
\node[anchor=east, text=sparkink, inner sep=0pt] at (-4, -48.5) {+ MXFP8 = SparkStreamer};
\fill[sparkorange] (0, -52.00) rectangle (22.62, -45.00);
\node[anchor=west, text=sparkink, inner sep=1.5pt, font=\scriptsize\bfseries] (a3) at (23.62, -48.5) {33.0\,s};
\draw[stepar] ([xshift=-2pt]a0.south east) .. controls +(5,-6) and +(9,0) .. (a1.east);
\node[anchor=west, text=figsys, inner sep=1pt, font=\scriptsize] at ([xshift=4pt, yshift=-3.5pt]a0.south east) {13.9$\times$};
\draw[stepar] ([xshift=-2pt]a1.south east) .. controls +(5,-6) and +(9,0) .. (a2.east);
\node[anchor=west, text=figsys, inner sep=1pt, font=\scriptsize] at ([xshift=4pt, yshift=-3.5pt]a1.south east) {1.37$\times$};
\draw[stepar] ([xshift=-2pt]a2.south east) .. controls +(5,-6) and +(9,0) .. (a3.east);
\node[anchor=west, text=figsys, inner sep=1pt, font=\scriptsize] at ([xshift=4pt, yshift=-3.5pt]a2.south east) {1.16$\times$};
\coordinate (ag) at ([xshift=62pt]a0.east);
\draw[totalar] (a0.north east) .. controls (ag) and (ag |- a3.east) .. ([xshift=1pt, yshift=-1.5pt]a3.east) node[pos=0.5, anchor=west, text=figsys, inner sep=2pt, font=\small\bfseries] {22.0$\times$};
\node[anchor=base west, font=\small\bfseries, text=sparkink, inner sep=0pt] at (-112, -73.0) {(b) 4$\times$RTX\,5090, 20\,s rollout (481 frames)};
\node[anchor=east, text=sparkink, inner sep=0pt] at (-4, -84.0) {Native H3, 50 steps};
\fill[black!22] (0, -87.50) rectangle (208.00, -80.50);
\node[anchor=west, text=sparkink, inner sep=1.5pt, font=\scriptsize] (b0) at (209.00, -84.0) {2{,}000\,s};
\node[anchor=east, text=sparkink, inner sep=0pt] at (-4, -96.5) {SparkStreamer};
\fill[sparkorange] (0, -100.00) rectangle (62.60, -93.00);
\node[anchor=west, text=sparkink, inner sep=1.5pt, font=\scriptsize\bfseries] (b1) at (63.60, -96.5) {79.98\,s};
\draw[totalar] ([xshift=-2pt]b0.south east) .. controls +(6,-7) and +(11,0) .. ([xshift=1pt]b1.east);
\node[anchor=west, text=figsys, inner sep=1pt, font=\small\bfseries] at ([xshift=6pt, yshift=-4.5pt]b0.south east) {25.0$\times$};
\begin{scope}[on background layer]
\draw[sparkline, dashed, line width=0.4pt] (0.00, -54.0) -- (0.00, -5.5);
\draw[sparkline, dashed, line width=0.4pt] (41.39, -54.0) -- (41.39, -5.5);
\draw[sparkline, dashed, line width=0.4pt] (72.69, -54.0) -- (72.69, -5.5);
\draw[sparkline, dashed, line width=0.4pt] (104.00, -54.0) -- (104.00, -5.5);
\draw[sparkline, dashed, line width=0.4pt] (145.39, -54.0) -- (145.39, -5.5);
\draw[sparkline, dashed, line width=0.4pt] (176.69, -54.0) -- (176.69, -5.5);
\draw[sparkline, dashed, line width=0.4pt] (208.00, -54.0) -- (208.00, -5.5);
\draw[sparkline, dashed, line width=0.4pt] (0.00, -102.0) -- (0.00, -78.5);
\draw[sparkline, dashed, line width=0.4pt] (41.39, -102.0) -- (41.39, -78.5);
\draw[sparkline, dashed, line width=0.4pt] (72.69, -102.0) -- (72.69, -78.5);
\draw[sparkline, dashed, line width=0.4pt] (104.00, -102.0) -- (104.00, -78.5);
\draw[sparkline, dashed, line width=0.4pt] (145.39, -102.0) -- (145.39, -78.5);
\draw[sparkline, dashed, line width=0.4pt] (176.69, -102.0) -- (176.69, -78.5);
\draw[sparkline, dashed, line width=0.4pt] (208.00, -102.0) -- (208.00, -78.5);
\end{scope}
\draw[sparkline, line width=0.5pt] (0, -104.0) -- (226.31, -104.0);
\draw[sparkline, line width=0.5pt] (0.00, -104.0) -- ++(0, -2);
\node[anchor=north, text=sparkgray, inner sep=1.5pt] at (0.00, -106.0) {20};
\draw[sparkline, line width=0.5pt] (41.39, -104.0) -- ++(0, -2);
\node[anchor=north, text=sparkgray, inner sep=1.5pt] at (41.39, -106.0) {50};
\draw[sparkline, line width=0.5pt] (72.69, -104.0) -- ++(0, -2);
\node[anchor=north, text=sparkgray, inner sep=1.5pt] at (72.69, -106.0) {100};
\draw[sparkline, line width=0.5pt] (104.00, -104.0) -- ++(0, -2);
\node[anchor=north, text=sparkgray, inner sep=1.5pt] at (104.00, -106.0) {200};
\draw[sparkline, line width=0.5pt] (145.39, -104.0) -- ++(0, -2);
\node[anchor=north, text=sparkgray, inner sep=1.5pt] at (145.39, -106.0) {500};
\draw[sparkline, line width=0.5pt] (176.69, -104.0) -- ++(0, -2);
\node[anchor=north, text=sparkgray, inner sep=1.5pt] at (176.69, -106.0) {1000};
\draw[sparkline, line width=0.5pt] (208.00, -104.0) -- ++(0, -2);
\node[anchor=north, text=sparkgray, inner sep=1.5pt] at (208.00, -106.0) {2000};
\node[anchor=north, text=sparkgray, inner sep=0pt] at (113.16, -117.0) {DiT time (s, log scale)};
\end{tikzpicture}
\caption{Where the speedup comes from: DiT time of a 20\,s rollout on one logarithmic axis, against official 50-step
native MiniMax-H3 (BF16) on the same GPUs; the large arrows give the total speedup. (a) The release candidate on four
H200 GPUs; each bar adds one change to the bar above it (the first replaces the whole native pipeline; Section~\ref{sec:efficiency}), and the small arrows give each step's speedup. (b) The
Stage-5 4-step model on four RTX\,5090 GPUs.}
\label{fig:speedup}
\end{figure}

\textbf{Protocol.} Figure~\ref{fig:speedup} follows the path from native H3 to the release candidate, and Table~\ref{tab:h200} isolates each switch. The four SparkStreamer configurations run through vLLM-Omni on four H200 GPUs for 481 frames with the same prompt, first frame, camera trajectory, seed and unified fast path, timed as in Section~\ref{sec:protocol}, so they differ only in attention and weight format. Native H3 runs its own pipeline (50 bidirectional steps from prompt and first frame, no camera; Appendix~\ref{app:measure}), so the first step in Figure~\ref{fig:speedup} compares two whole systems.

\textbf{Sparsity and quantization reinforce each other.} Native H3 samples the whole clip bidirectionally in 50 steps
and takes 726.9\,s; converting it to chunk-causal 4-step generation already brings the dense BF16 model to 52.4\,s
(13.9$\times$). Within this 4-step model, both trained-in accelerations pay off independently and compound beyond their
separate gains: \rola{} sparse attention alone cuts the rollout from 52.4 to 38.2\,s (1.37$\times$), and MXFP8 alone
cuts it to 47.0\,s (1.12$\times$). Turning both on together reaches \best{33.0\,s}, \textbf{22.0$\times$} faster than native H3 (1.59$\times$ over dense BF16,
exceeding the 1.53$\times$ product of the two standalone factors)---once sparsity removes most long-window attention,
linear projections account for a larger share of the step, so quantization delivers a larger gain on the sparse model
(1.16$\times$) than on the dense one (1.12$\times$).

\textbf{Two GPU architectures, one trained format.} Because Hopper (SM90) lacks native block-scaled matrix units, the
engine executes the trained MXFP8 weights through a dedicated SM90 FP8 fast path: per-channel column-major E4M3 weights
are pre-cached at load time, activations are quantized per token in a single-pass Triton kernel, and Hopper TMA
accelerates the block-sparse attention kernel while persistent history KV caches eliminate repeated window transforms. This path approximates the trained arithmetic (relative RMS error 4.48\%, against 3.78\% for MXFP8; Appendix~\ref{app:measure}).
Pre-caching the FP8 weights trades 4.7\,GiB of HBM per card (58.1 to 62.8\,GiB) for direct FP8 tensor-core throughput.
On Blackwell (RTX\,5090), block-scaled MMA is native, so weights run unconverted and, with sparse attention, cut block time by 66.8\% (Appendix~\ref{app:measure}).

\begin{table}[t]
\centering
\caption{Each acceleration switch on its own and combined (Figure~\ref{fig:speedup} shows the cumulative path): DiT time
and peak memory per GPU of the release candidate on four H200 GPUs for a 20\,s rollout, with MXFP8 on the SM90 FP8
fast path. Dense keeps every eligible history block and sparse keeps 10\%; the \rola{} low-rank branch stays on in
both. Appendix~\ref{app:measure} gives per-block kernel times on one RTX\,5090, where MXFP8 runs natively.}
\label{tab:h200}
\scriptsize
\setlength{\tabcolsep}{6pt}
\begin{tabular}{@{}lllrr@{}}
\toprule
 & & & \multicolumn{2}{c}{4$\times$H200, 20\,s rollout} \\
\cmidrule(l){4-5}
Model & Attention & Weights & DiT time & Peak memory \\
\midrule
SparkStreamer (4 steps) & dense & BF16 & 52.4\,s & 58.1\,GiB \\
 & sparse & BF16 & 38.2\,s & 58.1\,GiB \\
 & dense & MXFP8 & 47.0\,s & 62.8\,GiB \\
 & sparse & MXFP8 & \best{33.0\,s} & 62.8\,GiB \\
\bottomrule
\end{tabular}
\end{table}

\subsection{Deployment}
\label{sec:deploy}
\textbf{From datacenter throughput to consumer hardware.} Table~\ref{tab:deploy} summarizes latency and memory on our three deployment
targets. On four H200 GPUs, the release candidate streams a 20\,s rollout at \best{1.14\,s} per chunk; concurrent tile decoding hides all but the last chunk's decoding: 34.5\,s end to end against 33.0\,s DiT.

\textbf{Consumer multi-GPU: 20 seconds under 100 seconds.} On four consumer RTX\,5090 GPUs
without NVLink, SparkStreamer completes a 20\,s (481-frame) audio-visual rollout, including video and stereo decoding, in
\best{96.62\,s} (79.98\,s DiT): \textbf{23.3$\times$} faster end to end (vs.\ 2{,}250\,s) and \textbf{25.0$\times$}
faster in DiT (vs.\ 2{,}000\,s) than official 50-step native H3 BF16 on the same GPUs. The first video pixels arrive
after 5.70\,s, peak driver memory stays at 31.06\,GiB (803\,MiB headroom) with GPU-resident KV and serial tile
decoding, and once the 5-chunk history window fills, DiT cost stays at \textbf{2.83\,s} per chunk across chunks 7--29
(video VAE: 0.44\,s per chunk).

\textbf{Single consumer card: 33B audio-visual streaming within 30\,GiB.} Prior H3 streaming systems need multi-GPU datacenter nodes
(Table~\ref{tab:compare}); the trained MXFP8 footprint (21.6\,GB on GPU with host-resident adaLN) lets a \emph{single}
RTX\,5090 run the complete 33B audio-visual model within 29.1\,GiB, finishing a 6.6\,s request in 126.7\,s end to end
(106.9\,s DiT) against 175.1\,s for the dense unfused path. These RTX\,5090 runs use the Stage-5 model
(Section~\ref{sec:protocol}) and give byte-identical outputs across runs and decode strategies
(Appendix~\ref{app:measure}).

\begin{table}[t]
\centering
\caption{Latency and memory on our three deployment targets (1344$\times$768, 24\,fps, stereo audio; timing as in
Section~\ref{sec:protocol}). The 4$\times$H200 row runs the Stage-7 release candidate; the RTX\,5090 rows run the Stage-5
4-step MXFP8 model (Appendix~\ref{app:measure}).}
\label{tab:deploy}
\scriptsize
\setlength{\tabcolsep}{4pt}
\begin{tabular}{@{}lrccccc@{}}
\toprule
GPUs & Frames (dur.) & First chunk & DiT & DiT / chunk & End to end & Peak mem / GPU \\
\midrule
4$\times$H200 & 481 (20\,s) & 2.2\,s & \best{33.0\,s} & \best{1.14\,s} & 34.5\,s & 62.8\,GiB \\
4$\times$RTX\,5090 & 481 (20\,s) & 5.70\,s & 79.98\,s & 2.76\,s & \best{96.62\,s} & 31.06\,GiB \\
1$\times$RTX\,5090 & 158 (6.6\,s) & 21\,s & 106.9\,s & 10.69\,s & 126.7\,s & 29.1\,GiB \\
\bottomrule
\end{tabular}
\end{table}

\section{Conclusion}
\label{sec:conclusion}

SparkStreamer turns H3, an offline 33B audio-visual generator, into a model that \textbf{streams video and stereo sound chunk by chunk}, following a camera trajectory. The base weights stay frozen; small adapters learn everything, in stages that move from camera-aware causal generation, through sparse attention and few-step distillation, to self-rollouts that reach 20\,s.

The result \textbf{runs fast} where we aimed: 22.0$\times$ faster than native H3 on four H200 GPUs; with the Stage-5 model, four RTX\,5090 GPUs generate 20\,s in 96.62\,s and one card holds the full 33B model (Section~\ref{sec:deploy}). The acceleration behind these numbers is
\textbf{part of the streaming recipe}: sparsity and quantization enter as pipeline stages, and with the full framework on, imaging and audio quality drop slightly over a 20\,s rollout. We release the weights, training pipeline and inference engine.

\subsection{Future Work}
Our next step is a streaming generator that runs in real time and responds interactively on a consumer card; the sparsity and quantization trained into SparkStreamer are its starting point.

\bibliographystyle{plainnat}
\bibliography{refs}

\beginappendix

\section{Related Work}
\label{app:related}

\paragraph{Streaming generators}
Table~\ref{tab:compare} compares SparkStreamer with representative streaming video generators. On H3,
SolarWM~\citep{huang2026solarwm} establishes the three-phase skeleton that SparkStreamer builds on---bidirectional
adaptation, block-causal generation, and self-forcing with DMD---and trains its H3 variant without sound; its recipe
cuts H3's 50 denoising steps to the 30 that our multi-step stages inherit. Two other H3 derivatives stream with sound:
RAVEN~\citep{lu2026raven} releases a preview adapter that keeps BF16 weights, and
StreamRender-H3~\citep{nvidia2026streamrender} renders semantic maps from a game engine on eight GB200 GPUs.
HelixWorld~\citep{ke2026helixworld} and EchoWM~\citep{zhang2026echowm} generate sound with video on LTX-2.3, while
Matrix-Game 3.0~\citep{wang2026matrixgame3}, WorldPlay2~\citep{zhang2026worldplay2},
LingBot-World~\citep{robbyant2026lingbotworld}, Yume-1.5~\citep{mao2026yume15} and ForgeWM~\citep{li2026forgewm} extend
video-only generation with long-horizon memory, richer controls or progressive causal training. The systems in
Table~\ref{tab:compare} that use low-bit formats apply them at deployment, and LongLive 2.0~\citep{chen2026longlive2}
trains a video-only streaming model in NVFP4. Where attention is reduced during training, it is linear, as in
SANA-WM~\citep{zhu2026sanawm} and Yume-1.5's history branch, or block-sparse and added to an already few-step model,
as in Light Forcing~\citep{lv2026lightforcing}. These two report their headline speed on one RTX\,5090 with 2.6B and
1.3B video-only models; the other systems that name their hardware use datacenter GPUs.

\paragraph{Few-step distillation and self-forcing}
Turning a multi-step bidirectional model into a few-step autoregressive generator means cutting denoising steps and
closing the gap between teacher-forced training and inference on the model's own output. DMD and
DMD2~\citep{yin2024dmd,yin2024dmd2} align the student's output distribution with the data through score differences,
while consistency models~\citep{song2023consistency} and their causal discrete
variants~\citep{zhu2026causalforcing,zhao2026causalforcingpp} train the student to jump to the trajectory endpoint
from any noise level. Our prior work CrossDistill~\citep{liu2026crossdistill} balances quality and diversity with
trajectory-level hybrid distillation. To curb autoregressive drift, Self Forcing~\citep{huang2025selfforcing} trains on
the student's own rollouts, Self Gradient Forcing (SGF)~\citep{zhuang2026sgf} propagates gradients through how earlier
chunks enter the history, and SGF+~\citep{su2026sgfplus} assigns separate parameters to denoising and history writing.
AnyFlow~\citep{gu2026anyflow} learns block-causal generation and step skipping jointly; SparkStreamer separates them
into Stages 2 and 4, validating each change alone and adapting sparse attention in between (Section~\ref{sec:method}).

\paragraph{Sparse attention and low-bit formats}
Long histories and consumer memory budgets call for less attention work and lower-precision arithmetic.
Our group's sparse-attention methods for video diffusion include RoPeSLR~\citep{liu2026ropeslr}, which
combines 3D-RoPE-driven sparse and low-rank attention, MoD~\citep{liu2026mod}, a dynamic sparse attention mechanism, and
\rola{}~\citep{zhang2026rola}, which routes the top-$k$ key blocks to exact softmax attention and summarizes the
remaining context with a gated low-rank branch. Light Forcing~\citep{lv2026lightforcing} applies block sparsity
directly to a few-step autoregressive model and spends extra training to recover quality, whereas
SparkDiffusion~\citep{liu2026sparkdiffusion} adapts sparsity while a bidirectional model is still multi-step, before
distillation. SLA2~\citep{zhang2026sla2} learns the routing between sparse and linear attention and fine-tunes low-bit
attention with quantization-aware training. MXFP8~\citep{rouhani2023mx} and NVFP4~\citep{nvidia2025nvfp4} are
block-scaled formats with native support on Blackwell GPUs. On H3 itself, released few-step versions add these
techniques separately and generate whole clips: Turbo-SLA~\citep{lightx2v2026turbosla} trains sparse-linear attention
and serves FP8, FastH3 trains video sparse attention~\citep{zhang2025vsa} in one release~\citep{fastvideo2026fasth3vsa}
and NVFP4 quantization-aware distillation in another~\citep{fastvideo2026fasth3qad}, and Sol-H3~\citep{nvidia2026solh3}
accelerates inference with sparse attention and fused kernels on B300 GPUs. SparkStreamer carries SparkDiffusion's
sparsity-before-distillation order into streaming audio-visual generation and trains MXFP8 inside self-forcing.

\section{Training Data}
\label{app:data}

This appendix covers how SparkStreamer-Data is generated, labeled and selected. It is not released.

\paragraph{Generation and camera labels}
We generate every clip with the base H3 model from a programmatic prompt that fixes a scene, a soundscape and one
camera instruction. Prompts are deterministic combinations of a hand-written scene library (urban, indoor, industrial,
natural and activity-specific settings) and fixed camera templates. The templates cover forward, backward, left, right,
up and down motion and left and right arcs, and every requested mode receives the same number of clips
(Table~\ref{tab:data}).
H3 generates the video and its stereo audio jointly in 50 sampling steps. Because H3 follows camera instructions only
partially, we take the supervision labels from the pixels: Depth Anything 3~\citep{lin2025da3}, feature tracking and
global bundle adjustment reconstruct per-frame camera-to-world poses, intrinsics and validity masks for each clip.

\paragraph{Label quality and scope}
Feature tracks held out of bundle adjustment measure the camera labels: the median per-clip reprojection error is 1.01\,px
(90th percentile 2.12\,px) and the median log-depth error is 0.050. The 15,908 clips (28.4\%) that pass all strict
geometric checks have a median reprojection error of 0.61\,px, against 1.20\,px for the rest. The clips are synthetic
and have no sensor ground truth, so a failed check marks a label as at risk rather than wrong. Training uses all clips,
and each clip keeps its diagnostics so that the strict subset can be selected. Wind and ambience dominate the audio:
removing the video condition changes H3's audio loss by only 0.07\%, so SparkStreamer-Data cannot test event-level audio--video synchrony.

\paragraph{Requested versus estimated motion}
Table~\ref{tab:adherence} compares each estimated trajectory with eight authored prototypes. Overall, 45.8\% of the
clips match their requested mode, 5.1\% match a different mode and 49.1\% match none. Horizontal translations adhere
most reliably (70--86\%), up and down requests split between the two vertical directions, and arcs almost never form (8 of 14,000 requests). We therefore balance SparkStreamer-Data across requested modes and supervise the model with the motion seen in the pixels.

\paragraph{Selection and encoding}
From 97,285 candidates that pass the media and label integrity checks, we select 56,000 clips under a quota of 7,000 per
requested mode and at most five clips per scene group. We split them by scene group into 53,347 training and 2,653
test clips, and all seven training stages use the full training split. Training encodes the first 158 frames of each clip
into 47 video latents of shape $[24,47,48,84]$ and its stereo audio into 263 audio latents of shape $[2,32,263]$, with
absolute camera-to-world poses in the OpenCV convention and loudness left unnormalized.

\begin{table}[t]
    \centering
    \caption{Overview of SparkStreamer-Data.}
    \label{tab:data}
    \small
    \begin{tabular}{@{}p{0.28\linewidth}p{0.64\linewidth}@{}}
        \toprule
        Item & Value \\
        \midrule
        Clips & 56,000 selected from 97,285 candidates \\
        Scene families & 16 \\
        Video & $1344\times768$, 24 fps, 175 frames \\
        Audio & Generated 32 kHz stereo sound \\
        Prompts & Scene library $\times$ camera templates, deterministic \\
        Camera modes & 8 requested, 7,000 clips each (estimated motion: Table~\ref{tab:adherence}) \\
        Scene motion & 16,998 static; 39,002 with a moving subject \\
        Camera labels & Per-frame poses, intrinsics, validity masks and quality measurements \\
        Strict geometry criteria & 15,908 clips (28.4\%) \\
        Compute & 8,668 GPU-h H3 denoising (54,479 clips logged); 412 GPU-h DA3 \\
        Split & 53,347 train / 2,653 test, scene-group disjoint \\
        Training representation & 158 frames, 47 video latents and 263 audio latents \\
        \bottomrule
    \end{tabular}
\end{table}

\begin{table}[t]
    \centering
    \caption{Requested camera mode versus pixel-estimated motion, in percent of the 7,000 clips per mode. A clip is
    assigned a mode only if exactly one of the eight authored prototypes fits its estimated trajectory (endpoint
    cosine $\ge$0.9, normalized position RMSE $\le$0.2, rotation error $\le$3$^\circ$, no time warping). Labels are
    Depth Anything 3 and bundle-adjustment estimates rather than sensor ground truth.}
    \label{tab:adherence}
    \small
    \begin{tabular}{@{}lrrrl@{}}
        \toprule
        Requested & Same mode & Other mode & No mode & Most frequent other \\
        \midrule
        Forward  & 73.2 & 0.0  & 26.8 & --- \\
        Backward & 69.9 & 0.1  & 30.0 & forward \\
        Left     & 79.8 & 0.0  & 20.1 & right \\
        Right    & 85.7 & 0.0  & 14.3 & --- \\
        Up       & 34.4 & 15.4 & 50.2 & down (15.0) \\
        Down     & 23.0 & 21.7 & 55.4 & up (20.8) \\
        Arc left & 0.0  & 3.1  & 96.9 & right (2.2) \\
        Arc right& 0.1  & 0.8  & 99.1 & right (0.5) \\
        \midrule
        All      & 45.8 & 5.1  & 49.1 & \\
        \bottomrule
    \end{tabular}
\end{table}

\section{Training Recipe and Compute}
\label{app:hyper}

Table~\ref{tab:stages} summarizes the seven stages. The paragraphs below give the settings and design reasons that
Section~\ref{sec:method} refers to; the full configurations are in the code repository.

\begin{table}[h]
\centering
\caption{Seven-stage training setup. Learning rates for Stages 5--7 list student / fake scorer. GPU-h: step compute of
the main run in H200 GPU-hours, summed over the 200 GPUs and including steps repeated after failure recovery; it
excludes startup, validation, checkpointing and idle time, which bring the estimated wall span to about 30,362 GPU-h.}
\label{tab:stages}
\small
\setlength{\tabcolsep}{4pt}
\begin{tabularx}{\linewidth}{c>{\raggedright\arraybackslash}X>{\raggedright\arraybackslash}X>{\raggedright\arraybackslash}Xcccr}
\toprule
Stage & Goal & Init & Objective & Steps & Samples/step & LR & GPU-h \\
\midrule
1 & audio-visual adaptation & H3 + fresh LoRA & flow matching (bidirectional) & 500 & 100 & 1e-4 & 1{,}088 \\
2 & block-causal & Stage 1 & flow matching (teacher forcing) & 300 & 100 & 3e-5 & 1{,}066 \\
3 & sparse adaptation & Stage 2 & same as Stage 2 (attention $\rightarrow$ RoLA) & 300 & 100 & 3e-5 & 1{,}561 \\
4 & 4-step distill & student: Stage 3; teacher: Stage 2 & discrete causal CD & 500 & 100 & 3e-5 & 3{,}667 \\
5 & QAT + self-forcing & student: Stage 4; scorers: Stage 1 & SGF + DMD, MXFP8 QAT & 200 & 50 & 2e-6 / 4e-7 & 1{,}419 \\
6 & dual-role & Stage 5 (two copies) & SGF+ + DMD, MXFP8 QAT & 1200 & 50 & 2e-6 / 4e-7 & 8{,}946 \\
7 & length extrapolation & Stage 6 & mixed-length SGF+ + windowed scoring & 600 & 50 & 2e-6 / 4e-7 & 9{,}757 \\
\midrule
Total & & & & & & & \textbf{27{,}505} \\
\bottomrule
\end{tabularx}
\end{table}

\paragraph{Adapters and attention}
Every stage trains adapters on the frozen 33B base: rank-384 LoRA on the attention and FFN projections of all 50
backbone blocks, and from Stage 3 on the \rola{} branch with rank 128, top-10\% key-block selection and blocks of 64
tokens. A chunk holds 5 video latents ($\approx$0.7\,s), attention covers the current chunk and at most 5 history
chunks, and the first two chunks of every rollout attend densely. Each attention head uses MM-RoPE on its first 96
channels and PRoPE on the last 32, so camera poses enter attention as relative transforms. We introduce \rola{} in the
multi-step Stage 3 because every step of the 4-step video schedule starts at $\sigma\ge0.8$, where the video content
cannot yet guide block selection. SparkDiffusion~\citep{liu2026sparkdiffusion} reports dark noise when it sparsifies a
few-step model directly, and Matrix-Game 3.0~\citep{wang2026matrixgame3} drops similarity-based routing because
similarity is unreliable at high noise. An earlier variant of our pipeline that added \rola{} only at the few-step
stage produced visibly blurrier video.

\paragraph{From many steps to four}
We make generation block-causal in Stage 2 and cut the steps only in Stage 4, so a many-step model exists for sparse
attention to be trained on in Stage 3. The split is also cheaper: SolarWM~\citep{huang2026solarwm} combines the two
changes with AnyFlow~\citep{gu2026anyflow}, which needs four forward passes per training step against one for flow
matching, and ForgeWM's ablation~\citep{li2026forgewm} also favors separating them. Stage 4 uses discrete causal
consistency distillation: the noise schedule is split into 48 bins, the four inference timesteps sit at bins 0, 12, 24
and 36, the dense Stage-2 model is the teacher, and the student's EMA copy provides the target. Stages 5--7 and
inference then share one 4-step schedule, $\sigma=(1,\,0.973,\,0.923,\,0.8,\,0)$ for video and
$\sigma=(1,\,0.9,\,0.75,\,0.5,\,0)$ for audio. The released recipe runs Stage 4 for a fixed 500 steps; in our main run
the audio consistency loss fell to 0.33$\times$ its first value by step 100 and then plateaued, so we judged readiness
by the one-jump error at the inference timesteps.

\paragraph{Self-rollout training}
Stages 5--7 train on the student's own rollouts and score them with DMD against a real scorer and a trained fake
scorer, both initialized from Stage 1; audio and video share one noise draw, and the audio DMD weight is 0.2. Stage 5
uses single-role SGF, and Stage 6 switches to SGF+, which separates history writing from denoising. SGF+ gives each
role a full model copy; duplicating the 33B base is prohibitive, so we follow the dual-LoRA variant in the SGF+ code,
which places two LoRA adapters on one frozen base. Our first change to SGF+ gives each role its own \rola{} adapters as
well ($\approx$2.1B additional parameters in total), with the writer initialized as a copy of the denoiser; the other
two concern quantization and follow below. To keep SGF+'s per-role reading of the conditions in H3's single-sequence layout, the
replay carries a second copy of the text and first-frame rows: noisy chunks read the copy the denoiser computes and
clean chunks the one the writer computes; audio rows split like video rows, clean ones writing and noisy ones
denoising. Stage 7 extends rollouts beyond the training clip: each step draws a
rollout of 50, 75, 100 or 145 latents, the scorers slide over it in windows of one training length, and camera
trajectories continue at constant velocity past the end of the data.

\paragraph{Quantization-aware training}
From Stage 5 on, the student's forward passes fake-quantize the weights and activations of the 300 attention and FFN
linear layers in the 50 backbone blocks to MXFP8 (E4M3 values in blocks of 32 with a power-of-two scale). Each LoRA is
merged into its base weight before quantization and gradients pass through a straight-through estimator, so training
sees the format the engine runs natively on the RTX\,5090; the H200 path approximates it with per-channel FP8 (Section~\ref{sec:efficiency}). The token refiner, the \rola{} projections and gates, adaLN, both
scorers and the Stage-6 writer correction stay unquantized. The remaining two changes to SGF+ concern the Stage-6 writer, which adds a BF16 correction on unquantized
activations to the quantized denoiser output (Equation~\ref{eq:s6}). A standard backward pass through this correction
leaks activation-quantization error into the denoiser LoRA's gradient, so we replace it with a custom backward pass that
removes the leak. In our main run, all 1,200 Stage-6 steps predate this fix; Stage 7 runs with it.

\paragraph{Audio}
We model 32\,kHz stereo audio at one latent per 25\,ms and train it jointly with video from Stage 1: attaching
SolarWM's~\citep{huang2026solarwm} silent-trained camera LoRA raises H3's audio flow-matching loss by 6--62\%. From
Stage 2 on, audio follows the chunk-causal layout with a 12-latent (300\,ms) early cutoff, which stays ahead of the
encoder's $\approx$290\,ms look-ahead. Encoding each 0.7\,s chunk independently would also prevent look-ahead leakage but
degrades audio at chunk seams.

\paragraph{Training scale}
We trained all seven stages on 25 nodes of 8 H200 GPUs (200 GPUs), with sequence parallelism 2 in Stages 1--4 and 4 in
Stages 5--7, starting from the H3 33B base weights. The main run used 27,505 H200 GPU-hours of step compute
(Table~\ref{tab:stages}).

\section{Evaluation Details}
\label{app:measure}

This appendix gives the timing protocols behind Section~\ref{sec:results} and the full scores behind its summary
tables.

\paragraph{H200 timing protocol}
For Table~\ref{tab:h200} and Figure~\ref{fig:speedup}, we time the release candidate (Stage 7, step 600, live weights)
with seed 8301 and batch size 1, run two warm-up requests and report the third. All four configurations run with
TP4/SP1, the Triton implementation of \rola{}, the 5-chunk history window, and the unified fast path enabled (fused
RoPE/PRoPE, persistent audio-visual history KV and \rola{} low-rank caches, timestep-cached adaLN projections, and
Hopper TMA block-sparse attention); timing covers the full 29-chunk rollout and history commits without decoding. The
dense variant raises the top-$k$ ratio from 0.1 to 1.0 within the same eligible history, and the BF16 variants keep
unquantized projections. On this Hopper (SM90) GPU, MXFP8 weights run the FP8 fast path: per-channel column-major
E4M3 weights are pre-cached at load time, activations are quantized per token by a single-pass Triton kernel, and the
linear layers run rowwise scaled matrix multiplications. Native H3 runs the vLLM-Omni MiniMax-H3 pipeline with USP4,
FlashAttention-3 and 50 steps, and we time its diffusion loop.

\paragraph{RTX\,5090 engine measurements}
The RTX\,5090 numbers in Section~\ref{sec:deploy} use the Stage-5 4-step architecture with randomly initialized \rola{}
weights. We time one DiT block (four linear projections and one attention) at TP4 per-rank shapes with synthetic top-0.1
routing. The dense BF16 block takes 10.97\,ms; block-sparse attention alone cuts it to 5.84\,ms, MXFP8 alone to
8.76\,ms, and both together to 3.64\,ms: attention
drops from 6.63 to 1.50\,ms and the projections from 4.34 to 2.13\,ms. These kernel times
exclude KV construction, adaLN, collectives and decoding, so
the request-level gains in Section~\ref{sec:deploy} are smaller. On the 20\,s (481-frame, 29-chunk) rollout with GPU-resident KV and
serial tile VAE decoding (timed after a 158-frame warm-up, excluding model loading and FFmpeg encoding), four RTX\,5090
GPUs finish end to end in 96.62\,s (23.3$\times$ faster than official 50-step native H3 BF16 at 2{,}250\,s; DiT 79.98\,s
CPU wall clock / 80.91\,s CUDA stream span, comprising 64.72\,s denoising and 16.12\,s KV commit on the CUDA stream;
13.24\,s video VAE; 0.64\,s audio VAE; 2.29\,s pixel conversion and host transfer), delivering the first video pixels in 5.70\,s and
holding steady-state DiT latency at 2.83\,s per chunk across chunks 7--29 within 31.06\,GiB peak driver memory
(31{,}804\,MiB on GPU~0, 803\,MiB headroom). A single RTX\,5090 runs the full 33B model within 29.1\,GiB and
finishes a 6.6\,s (158-frame) request in 126.7\,s against 175.1\,s for the dense, unfused path.

\paragraph{Numerical accuracy}
MXFP8 quantization has a relative RMS error of 3.78\%; the SM90 FP8 fast path measures 4.48\%. Repeated runs under each
configuration produce bit-identical latent digests (SHA-256), while the fused TMA, history-cache, and FP8 kernels alter
floating-point accumulation order relative to earlier unfused baselines as expected. With all key blocks selected, the
block-sparse kernel matches dense attention to 0.31\%, confirming that it computes exact attention over the blocks it
keeps.

\end{document}